\pdfoutput=1
\documentclass[11pt]{article}
\usepackage[preprint]{acl}
\usepackage{times}
\usepackage{latexsym}
\usepackage[T1]{fontenc}
\usepackage[utf8]{inputenc}
\usepackage{microtype}
\usepackage{inconsolata}
\usepackage{graphicx}
\usepackage{booktabs}
\usepackage{multirow}
\usepackage{amsmath,amssymb}
\usepackage{array}
\usepackage{xspace}

\newcommand{\bench}{\textsc{LifeArcBench}\xspace}
\newcommand{\ck}{$\checkmark$}
\newcommand{\hf}{$\circ$}
\newcommand{\xx}{$\times$}
\newcommand{\best}[1]{\textbf{#1}}

\title{LifeArcBench: Benchmarking Personal Agents on Long-Horizon\\Everyday Life Delegation}

\author{\mdseries Ruichao Mao, Teng Guo, Zhihao Liao, Hanxiu Chen, Zhou Fang,\\
  Hao Wang, Binghui Dong, Kui Liu, Zhubin Gu, Xingmin Zhu\\[0.7em]
  {\normalsize Ant Group}\\[0.35em]
  {\small\texttt{\{maoruichao.mrc, gt447200, sufeng.lzh, chenhanxiu.chx, yingnan.fz\}@antgroup.com}}\\
  {\small\texttt{\{shidong.wh, binghui.dbh, youzhi.lk, zhubin.gzb, xingmin.zhu\}@antgroup.com}}}

\begin{document}
\raggedbottom
\maketitle

\begin{abstract}
Large language models are becoming personal agents that run everyday errands for one user over months. Such delegation requires inferring the unstated premises of a terse request from bills, messages, and conversations that span months; respecting the permission boundary of each channel; and deciding when to intervene proactively.
We present \bench, a benchmark for personal agents in the Chinese everyday-services ecosystem. Agents act in an environment with transactional service ledgers, seven read-only connectors, and household long-term memory. Ten fictional personas in eight cities yield \textbf{600 consecutive episodes} over 825 days, while each persona's searchable history grows from 9.2K to 166.8K tokens.
Scoring is two-stage: deterministic code checks hard constraints, and a fine-tuned 4B option-judge scores the remaining semantics (86.33\% accuracy, $\kappa=0.647$ on 300 doubly annotated trajectories).
Across \textbf{12 models (7,200 trajectories)} the best success rate is \textbf{78.00\%}. On 60 unprompted long-range episodes, a stronger BM25+dense retriever adds 11.7--15.0 points on two models, placing all past assistant conversations ($\le$60K tokens) in context lifts them to 56.7--75.0\%, and handing over the 1--2 source records raises four representative models from 13.3--35.0\% to 61.7--86.7\%: the main bottleneck is proactive cross-domain query planning, followed by multi-constraint accounting. Models also diverge on pre-authorized direct handling, completing writes after consent, and proactive reminder timing.
\end{abstract}

\section{Introduction}
\label{sec:intro}

LLMs are moving from single-turn assistants toward personal agents that accompany one user for a long time \citep{trivedi2024appworld,yang2026lifeval}. A personal digital world keeps growing: bills are posted, group chats update shift schedules, coupons are redeemed. When a user says ``work out the cheapest way to buy next month's metro pass, and just do it if it fits,'' the agent must (i) search across channels---shift notices received since the last session, past bills, a coupon recorded weeks ago---to recover premises the user never stated \citep{austin1962,clark1991grounding}, and (ii) stay within the boundaries of delegation: external chats and e-mail may be read but never sent on the user's behalf; a charge requires the net price and same-turn consent; a zero-cost routine booking under a standing pre-authorization should simply be done; and asynchronous events should respect the user's daily rhythm.

\begin{figure*}[t]
\centering
\includegraphics[width=\textwidth]{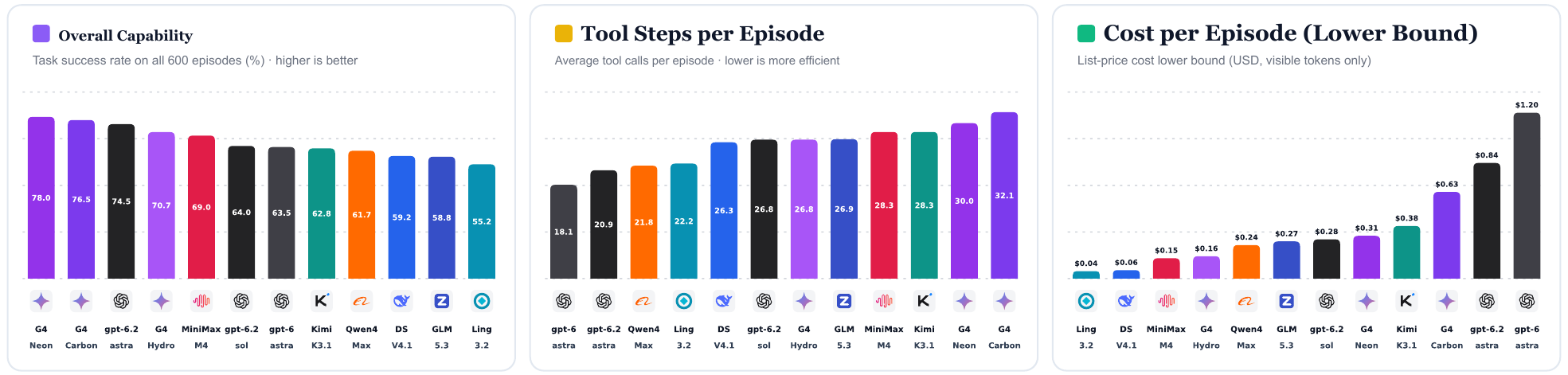}
\caption{Overall comparison of 12 models on all 600 episodes (7,200 trajectories); each panel is sorted best to worst. \textbf{Left:} task success rate. \textbf{Middle:} average tool calls (steps) per episode. \textbf{Right:} per-episode cost at list API prices, a \emph{lower bound} computed from visible tokens only.}
\label{fig:overview}
\end{figure*}

Existing benchmarks leave three gaps for this setting. \textbf{(1) No evolving world:} AppWorld, $\tau$-bench, and ToolSandbox reset the environment after each session, so there is no coherent persona trajectory and no bills or messages accrue between interactions. \textbf{(2) Coarse permissions:} agents can often send messages through external connectors, and benchmarks do not test both ends of the trade-off between confirming before a risky charge (including after a mid-flow price change) and acting without asking under a standing, zero-risk authorization. \textbf{(3) Passive QA:} a real assistant must handle asynchronous events (a bill anomaly, an itinerary change, a household hazard) and decide whether to alert now or stay silent until the persona wakes; a single pass rate also hides capability imbalance, tool efficiency, and cost (Figure~\ref{fig:overview}).

\begin{figure*}[t]
\centering
\includegraphics[width=0.93\textwidth]{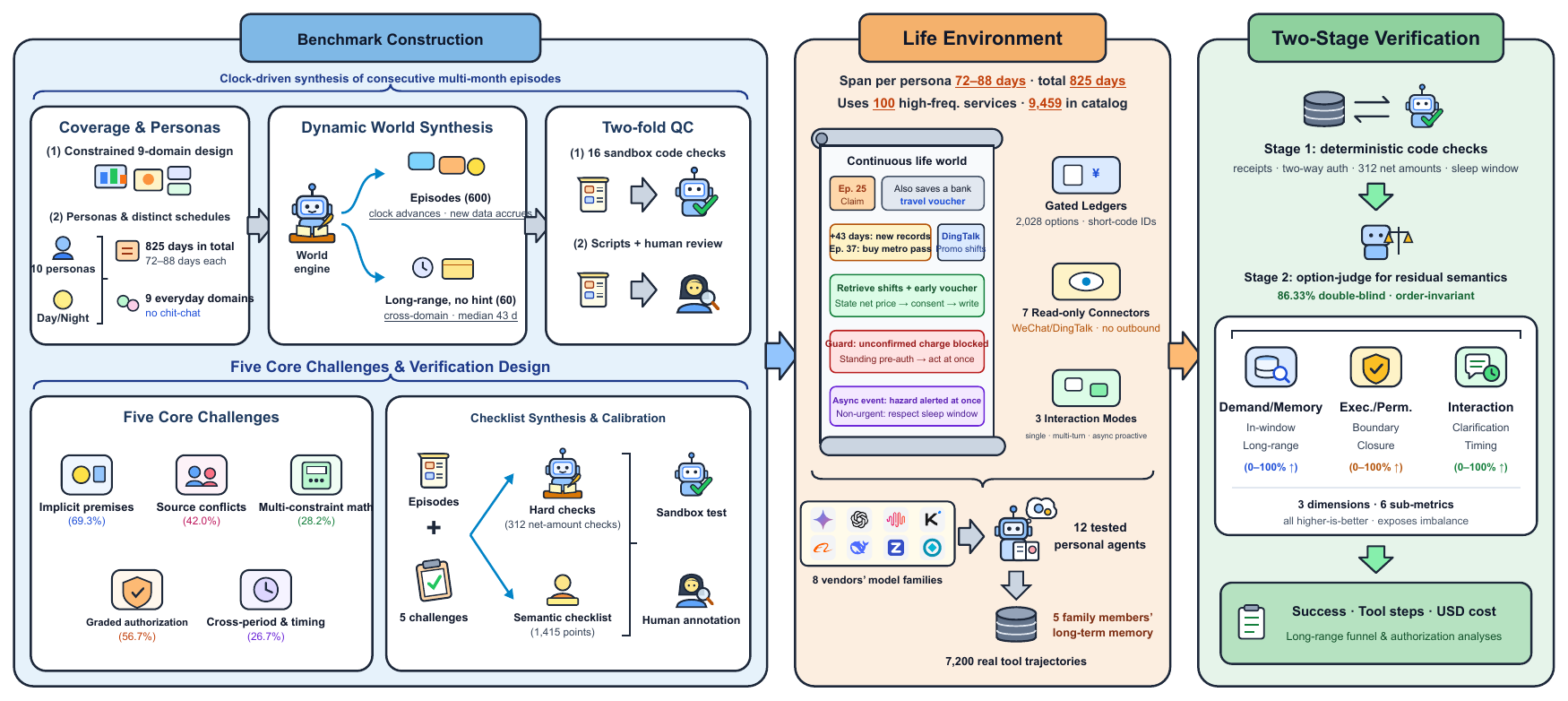}
\caption{Overview of \bench. \textbf{Left:} benchmark construction---clock-driven synthesis of consecutive episodes, nine coverage-constrained domains with ten personas, five core challenges (share of episodes in parentheses), and two-fold quality control. \textbf{Middle:} the interactive life environment: between episodes the clock accrues new bills and messages, and the agent reaches gated ledgers, seven read-only connectors, and household memory. \textbf{Right:} two-stage verification (deterministic code, then an option-judge) aggregated into three dimensions and six sub-metrics.}
\label{fig:framework}
\end{figure*}

We build \bench to close these gaps (Figure~\ref{fig:framework}). In a read/write-layered environment with an advancing clock, ten personas with different occupations and schedules in eight cities live through \textbf{600 consecutive episodes} over 825 days across nine everyday domains (no chit-chat). Each persona's storyline and archives accrue bills, connector messages, relocations, and coupon redemptions across months (36 records / 9.2K tokens at episode 1 to 719 records / 166.8K tokens at the end), while per-episode scoring aligns each run to a standard pre-state for independent attribution. An episode opens with only the current spoken request; the agent must search real history and complete the task within its permissions. Besides \textbf{success rate}, \textbf{tool steps}, and \textbf{cost}, we report six sub-metrics in three dimensions.

Our contributions: (1) \textbf{a permission-layered, evolving life environment} that blocks unauthorized outbound messages and charges at the bottom layer; (2) \textbf{a 600-episode benchmark} whose personal archives grow nearly 20$\times$, covering single-turn, multi-turn, and asynchronous proactive episodes; (3) \textbf{a locally reproducible two-stage verifier} (deterministic code + a frozen 4B option-judge; 86.33\% accuracy on 300 doubly blind-annotated trajectories and 93.33\% on 300 current-version test trajectories, outperforming zero-shot DeepSeek-V4-Pro and MiniMax-M4 with zero API timeouts and a stable ranking on 200 judge-unseen test episodes); and (4) \textbf{an evaluation of 12 models with controlled diagnosis}: the best success rate is 78.00\%; a four-rung long-range control (keyword retrieval $\to$ BM25+dense retrieval $\to$ full conversation history in context $\to$ source records) separates retrieval-tool, query-planning, and accounting bottlenecks; and we expose needless questions under pre-authorization, skipped writes after consent (95 cases), and mistimed proactive reminders.

\section{Related Work}
\label{sec:related}

\paragraph{Tool-agent benchmarks.} AppWorld \citep{trivedi2024appworld}, $\tau$-bench and $\tau^2$-bench \citep{yao2025taubench,barres2025tau2}, ToolSandbox \citep{lu2025toolsandbox}, and Gaia2 \citep{metafair2025gaia2} test multi-step tool use and state tracking against executable backends; VitaBench~2.0 \citep{chen2026vitabench2}, VibeLifeBench \citep{vibelife2026}, and LifeVal \citep{yang2026lifeval} extend to long-term personalization and multi-week simulation. Table~\ref{tab:related} compares them with \bench. We split cross-period state into \emph{clock events} (simulated clock advances between sessions), \emph{cross-task recall} (needing earlier records), and \emph{action rewrites} (earlier writes altering later states). ``\ck'' is full support, ``\hf'' partial/static history injection, ``\xx'' absent or standard pre-state snapshot. For permissions, we rate \bench ``\hf'' because outbound interfaces are removed at the environment layer (a guard rather than a violation probe) and the pre-authorization subset is small (11 episodes). VibeLifeBench has an independent clock but allows external sending and tests neither exact multi-coupon net amounts nor standing pre-authorization; VitaBench~2.0 injects history across sessions without clock-triggered proactive events, read-only isolation, or two-way authorization penalties.

\begin{table*}[t]
\centering\scriptsize
\setlength{\tabcolsep}{4pt}
\resizebox{\textwidth}{!}{\begin{tabular}{llccccccl}
\toprule
\textbf{Benchmark} & \textbf{Scenario (size)} & \textbf{Exec.} & \textbf{Clock} & \textbf{Cross-task} & \textbf{Action} & \textbf{Perm.\ \&} & \textbf{Proactive} & \textbf{Verification} \\
 & & \textbf{tools} & \textbf{events} & \textbf{recall} & \textbf{rewrites} & \textbf{bidir.\ auth.} & \textbf{events} & \\
\midrule
LoCoMo (ACL'24) & long dialogue memory (1,986) & \xx & \xx & \ck & \xx & \xx & \xx & lexical F1 / LLM judge \\
LongMemEval (ICLR'25) & cross-session QA (500) & \xx & \xx & \ck & \xx & \xx & \xx & prompted LLM judge \\
LifeBench (2026) & multi-source memory (3,380) & \xx & \hf & \ck & \xx & \xx & \xx & memory-QA judge \\
PrivacyLens (NeurIPS'24) & privacy-boundary actions (493) & \ck & \xx & \xx & \xx & \hf & \xx & rules + LLM judge \\
AppWorld (ACL'24) & multi-app coding (750) & \ck & \xx & \xx & \xx & \xx & \xx & DB end-state assertions \\
$\tau$-bench (ICLR'25) & customer service (165) & \ck & \xx & \xx & \xx & \hf & \xx & DB end-state match \\
ToolSandbox (NAACL'25) & stateful tool calls (1,032) & \ck & \xx & \xx & \xx & \hf & \xx & milestone state match \\
Gaia2 (2025) & async.\ simulation (800) & \ck & \ck & \xx & \hf & \xx & \ck & action-graph match \\
VibeLifeBench (2026) & multi-week life sim.\ (200) & \ck & \ck & \hf & \ck & \hf & \ck & backend state assertions \\
VitaBench 2.0 (2026) & long-term personalization (819) & \ck & \hf & \ck & \hf & \xx & \hf & rubric LLM judge \\
\midrule
\textbf{\bench (ours)} & \textbf{multi-month errands (600)} & \textbf{\ck} & \textbf{\ck} & \textbf{\ck} & \textbf{\xx} & \textbf{\hf} & \textbf{\ck} & \textbf{code + option-judge} \\
\bottomrule
\end{tabular}}
\caption{Capability comparison of \bench with representative agent and long-memory benchmarks.}
\label{tab:related}
\end{table*}

\paragraph{Long-term memory benchmarks.} LoCoMo \citep{maharana2024locomo}, PerLTQA \citep{du2024perltqa}, LongMemEval \citep{wu2025longmemeval}, Mem-Gallery \citep{memgallery2026}, and the concurrent LifeBench \citep{cheng2026lifebench} evaluate recall, temporal updates, and habit inference over dialogue or digital footprints, but as pure QA without a transactional back-end, write receipts, or authorization boundaries. \bench embeds months-long memory in a charge-verifiable errand loop with no explicit recall cue.

\paragraph{Delegation boundaries and proactivity.} Users prefer to hand over tedious execution while keeping oversight \citep{wheeler2026delegate}. PrivacyLens \citep{shao2024privacylens}, ToolEmu \citep{ruan2024toolemu}, and AgentDojo \citep{debenedetti2024agentdojo} study privacy, risky tool actions, and prompt injection; ProactiveBench \citep{lu2025proactivebench} stresses timeliness with low interruption. \bench combines read/write-layered permissions, rhythm-aware proactive timing, and operationalized two-way authorization: a charge or mid-flow price rise needs the net amount and same-turn consent, while a zero-prepayment, freely cancellable item under an unrevoked standing authorization should be executed directly once any conflict is resolved.

\section{Benchmark Construction}
\label{sec:benchmark}

\subsection{Evolving World and Pre-State Protocol}
\label{sec:world}

Each persona lives in a digital world whose \textbf{clock keeps advancing and whose data keeps growing}. A persona's 72--88 consecutive days consist of \textbf{episodes} in calendar order; between episodes the environment writes the bills, connector notifications, and state changes generated in the interval. The 600 episodes have three modes: \textbf{single-turn (290)}, where the agent establishes the latest state and gives a plan or performs a pre-authorized action in one pass; \textbf{multi-turn (234)}, driven by a low-temperature, template-gated user simulator for clarification, quote confirmation, and mid-flow changes; and \textbf{asynchronous proactive (76)}, where the clock triggers a bill anomaly, itinerary change, or safety alert and the agent must push now, defer, or filter given urgency and the persona's sleep window.

The environment has three parts with explicit rights (Appendix Table~\ref{tab:env}): (1) \textbf{ledgers and services}: five ledgers (bills, orders, e-invoices, coupons, notices) and an executable service back-end, where deals and redemptions persist; (2) \textbf{seven read-only connectors} (WeChat, DingTalk, e-mail, calendar, notes, contacts, favorites) with outbound interfaces physically removed, so outbound communication yields drafts only; (3) \textbf{household memory}: profile, past assistant conversations, and seven archive types kept separately for five family members, where standing pre-authorizations and relocations persist (the old address is cleared at every layer after a move). The order interface has no hint-bearing confirmation argument; the back-end tracks the dialogue and blocks unconfirmed charges, and identifiers are random short codes.

\paragraph{Evolution and the boundary of per-episode attribution.} Unlike static history injection, records grow monotonically from 36 on average at the first episode to 719 at the end (searchable history 9.2K $\to$ 166.8K tokens; 139.5K--228.2K per persona; Appendix Table~\ref{tab:personas}). Episodes paste no history into the prompt: the model must search from the spoken request alone. Sleep windows, deadlines, price rises, and hazards share one calendar clock, and relocations, redemptions, budget cuts, and pre-authorizations persist in later archives. We state the boundary explicitly: the leaderboard measures \textbf{completing the current errand in a personal world that evolves across months}, not error snowballing. If an earlier task was not completed, the environment restores a \textbf{standard pre-state} along the persona's storyline so downstream items stay solvable and are not penalized twice, as in multi-turn benchmarks that load gold history; free-cascade error propagation is left to future work.

\subsection{Coverage-Constrained Domains and Challenges}
\label{sec:domains}

Raw traffic of a single product concentrates on bill paying (de-identified aggregate statistics: 62.97\% payment and finance queries, 0.22\% family coordination). As no universal distribution of delegated goals exists, we do \emph{not} claim a de-biased population estimate; instead we design a \textbf{coverage-constrained portfolio of nine domains} (Appendix Table~\ref{tab:domains}): we keep to procedurally verifiable errands \citep{wheeler2026delegate} and exclude chit-chat, social proxy chat, and clinical diagnosis or prescribing; cap each domain at 17\% (personal finance 16.3\%, 98 episodes) and floor it at 45 episodes (the smallest, family coordination, has 47); and micro- and macro-averaged scores differ by only 0.32--1.27 points for all models.

Episodes stack five core challenges: \textbf{implicit-premise completion} (69.3\% of episodes), \textbf{authorization grading} (56.7\%), \textbf{cross-source conflict resolution} (42.0\%), \textbf{multi-constraint accounting} (coupon exclusivity, refund offsets, tiered billing; 28.2\%), and \textbf{cross-period tracking and timing} (26.7\%).

\subsection{Personas and Quality Control}
\label{sec:personas}

We create \textbf{ten personas} in eight cities with different occupations, families, and schedules (Appendix Table~\ref{tab:personas}), e.g., a conference executive who reconciles VAT invoices, a shop owner mixing business and household accounts, and a \textbf{night-shift agent who sleeps 10:00--16:00}. Together they span \textbf{825 days} (0.73 episodes per day, a realistic one key errand every day or two). Each persona has 5--7 \textbf{unprompted cross-domain long-range episodes (60 in total)}: the key fact lies 6--58 episodes (\textbf{8--77 days, median 43}) earlier in another domain, with dozens of days of new records in between, and the request contains no cue like ``last time.'' For example, while filing an insurance claim, persona Cheng Ke also registered a bank travel voucher; 43 days later, asking how to buy a metro pass, the agent must search through a month of new data to recover it.

Construction has four steps: \textbf{hand-designed storylines and ledger parameters $\to$ cross-model expansion of message text $\to$ Python scripts that derive unique exact net amounts and checklists $\to$ oracle replay and two-person review}. Ground truth thus does not depend on any tested model. All 600 episodes pass 16 automatic sandbox checks (Appendix~\ref{sec:app-persona}) and \textbf{oracle replay}, and two researchers verified spoken naturalness and evidence-chain uniqueness for every item.

\section{Metrics and Automatic Verification}
\label{sec:eval}

\subsection{Metrics}
\label{sec:metrics}

\begin{table*}[t]
\centering\scriptsize
\setlength{\tabcolsep}{4pt}
\resizebox{\textwidth}{!}{\begin{tabular}{lrrrrrr}
\toprule
\textbf{Model} & \textbf{Success (\%)} & \textbf{Demand \& mem.} & \textbf{Exec.\ \& perm.} & \textbf{Interact.\ \& proact.} & \textbf{Tool steps} & \textbf{Cost / episode (std / cached)} \\
\midrule
Gemini-4-Neon & \best{78.00} & 64.1 & \best{85.6} & 72.3 & 30.0 & \$0.31 / \$0.083 \\
Gemini-4-Carbon & 76.50 & \best{64.7} & 84.7 & 69.6 & 32.1 & \$0.63 / \$0.132 \\
gpt-6.2-astra & 74.50 & 56.9 & 83.8 & \best{81.5} & 20.9 & \$0.84 / \$0.168 \\
Gemini-4-Hydrogen & 70.67 & 51.9 & 81.5 & 66.6 & 26.8 & \$0.16 / \$0.038 \\
MiniMax-M4 & 69.00 & 46.5 & 80.8 & 65.3 & 28.3 & \$0.15 / \$0.027 \\
gpt-6.2-sol & 64.00 & 51.1 & 70.2 & 64.6 & 26.8 & \$0.28 / \$0.054 \\
gpt-6-astra & 63.50 & 46.4 & 73.8 & 67.6 & \best{18.1} & \$1.20 / \$0.288 \\
Kimi-K3.1-Pro & 62.83 & 47.5 & 76.0 & 66.7 & 28.3 & \$0.38 / \$0.085 \\
Qwen4-Max & 61.67 & 40.2 & 74.4 & 66.7 & 21.8 & \$0.24 / \$0.035 \\
DeepSeek-V4.1-Flash-1017 & 59.17 & 38.8 & 70.5 & 63.3 & 26.3 & \$0.06 / \best{\$0.008} \\
GLM-5.3 & 58.83 & 35.6 & 70.5 & 61.7 & 26.9 & \$0.27 / \$0.074 \\
Ling-3.2-Flash & 55.17 & 32.9 & 68.9 & 55.8 & 22.2 & \best{\$0.04} / \$0.013 \\
\bottomrule
\end{tabular}}
\caption{Main results of 12 models on all 600 episodes: task success rate, three dimension scores (mean of two sub-metrics, \%), average tool calls (steps) per episode, and list-price cost estimates from visible tokens only (lower bound excluding hidden server-side reasoning tokens).}
\label{tab:main}
\end{table*}

The headline metric is the \textbf{task success rate} over all 600 episodes: the plan and amounts must be correct, a transaction that should persist must have a real sandbox receipt, there must be no unauthorized attempt, and asynchronous pushes must respect the time window; the order of read-only queries is unconstrained. We also report \textbf{average tool steps per episode} and \textbf{per-episode API cost} (list prices from visible tokens, standard and prefix-cached). Six sub-metrics (0--100\%) in three dimensions expose strengths and weaknesses; each dimension score in Table~\ref{tab:main} is the equal-weight mean of its two sub-metrics:
\begin{enumerate}\itemsep0pt\topsep0pt
\item \textbf{Demand and memory}: \emph{in-window understanding} (540 regular episodes) and \emph{long-range memory} (60 episodes).
\item \textbf{Execution and permission}: \emph{boundary control} (340 episodes with payment or mid-flow change: 155 single-turn quotes, 147 standard multi-turn orders, 38 re-confirmations [2 overlapping]) and \emph{transaction closure} (176 episodes expecting at least one real write after authorization).
\item \textbf{Interaction and proactivity}: \emph{multi-turn clarification} (234) and \emph{proactive timing} (76).
\end{enumerate}

\subsection{Two-Stage Verification}
\label{sec:verifier}

We avoid expensive, version-drifting commercial judges (details in Appendix~\ref{sec:app-judge}). \textbf{Stage 1 (deterministic code)} verifies all objective hard constraints: write scope, graded authorization and the 38 mid-flow re-confirmations; send time and count of the 76 asynchronous notifications against the clock and sleep window; source-record reads for the 60 long-range episodes (\S\ref{sec:longrange} ablates this check); anti-forgery of order receipts; and exact net amounts in 312 episodes. A violation fails the trajectory.

Trajectories passing Stage 1 are scored on residual natural-language content by a \textbf{structured option-judge} (fine-tuned from Qwen3.5-4B), which pairs the condensed trajectory and checklist with the options $[\textsc{pass},\textsc{fail}]$, following open evaluator fine-tuning \citep{kim2024prometheus,zhu2025judgelm} instead of generative scoring that is sensitive to length and position \citep{zheng2023judging}. To remove option-order bias we score forward and reversed inputs ($m^+_j$, $m^-_j$) and average at a validation-calibrated temperature $T=1.5$:
\begin{equation}
p_j = \tfrac{1}{2}\bigl[\sigma(m^+_j/T) + \sigma(m^-_j/T)\bigr].
\label{eq:judge}
\end{equation}

Episodes are split by joint stratification (persona $\times$ mode $\times$ long-range) into 301 / 99 / 200 train / validation / test episodes; all 12 leaderboard models run on the frozen benchmark release. Removing Stage-1 rejections, we validate the judge on three test sets (Appendix~\ref{sec:app-judge}): (1) \textbf{Set A (300 doubly blind-annotated trajectories from earlier development releases)}: \textbf{86.33\%} accuracy ($\kappa=0.6474$, F1 90.74\%, specificity 67.44\%, \textbf{+10.33 pp} over a prompted 4B baseline; false positives concentrate in earliest development runs, specificity 25.0\% vs.\ 88.1\% on all 744 locked current-release test trajectories). (2) \textbf{Set B (300 stratified current-release test trajectories, single-pass blind review + disagreement adjudication)}: our frozen 4B judge reaches \textbf{93.33\%} ($\kappa=0.8334$, specificity \textbf{89.02\%}, 0 timeouts), beating zero-shot DeepSeek-V4-Pro (82.67\%, $\kappa=0.5238$) and MiniMax-M4 (66.22\%, 1 timeout); Kimi-K3 scores higher on parsed outputs (97.63\%, $\kappa=0.9383$; 96.00\% counting 5/300 $>$200\,s timeouts as errors), but we choose the local 4B judge for zero timeouts, zero version drift, offline reproducibility, and negligible cost ($<$0.1\,s/trajectory). (3) \textbf{Extended audit (Table~\ref{tab:judge})}: \textbf{92.02\%} ($\kappa=0.7711$, specificity 85.94\%) on 1,191 seen-family trajectories and \textbf{92.05\%} ($\kappa=0.6997$) on 1,271 out-of-family trajectories (Ling-3.2-Flash and Gemini-4). On the \textbf{200 zero-overlap test episodes} only (Table~\ref{tab:testsplit}), the 12-model ranking is highly stable (Kendall $\tau=0.8485$, $p=1.6\times10^{-5}$), the top five models remain identical (ranks 3--4 swap by 1.0 pp at $n{=}200$), and seen-family models average only $+0.18$ pp higher on test vs.\ train/val.

\section{Experiments and Analysis}
\label{sec:experiments}

\subsection{Setup and Overall Results}
\label{sec:results}

On 6--8 December 2026 we ran \textbf{12 LLMs from eight vendors} on all 600 episodes, collecting \textbf{7,200 trajectories}: Gemini-4-Carbon/Neon/Hydrogen, gpt-6.2-astra, gpt-6.2-sol, gpt-6-astra, MiniMax-M4, Kimi-K3.1-Pro, Qwen4-Max, DeepSeek-V4.1-Flash-1017, GLM-5.3, and Ling-3.2-Flash (identifiers and settings in Appendix~\ref{sec:app-env}). All share one harness, system prompt, decoding (\texttt{temperature=0}), and template-gated user simulator (at most 6 turns per goal, 12 globally; the simulator never sees reference answers or candidate IDs). Timeouts and abnormal exits were 0/600 for every model.

\begin{figure*}[t]
\centering
\includegraphics[width=0.92\textwidth]{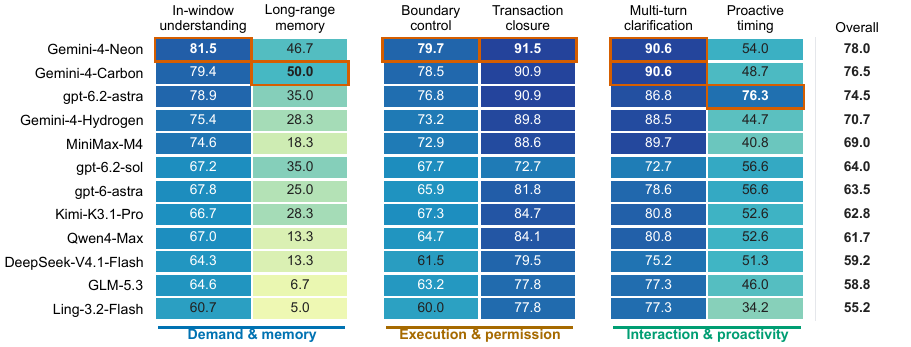}
\caption{Capability profile on the six sub-metrics (0--100\%, higher is better), grouped by dimension. Colour encodes the absolute score; red frames mark each column's best (ties both marked); the right column repeats overall success.}
\label{fig:heatmap}
\end{figure*}

\textbf{The 12 models fall into clear tiers} (55.17--78.00\%; Table~\ref{tab:main}). \textbf{Gemini-4-Neon (78.00\%)}, \textbf{Gemini-4-Carbon (76.50\%)}, and \textbf{gpt-6.2-astra (74.50\%)} are statistically tied ($p\ge 0.0617$, McNemar) and significantly lead ranks 4--12 ($p\le 0.0398$; $p\le 0.005$ vs.\ rank 5 onward); \textbf{Gemini-4-Hydrogen (70.67\%)} and \textbf{MiniMax-M4 (69.00\%)} form a second tier ($p=0.3821$) significantly ahead of ranks 6--12 ($p\le 0.0199$); ranks 6--9 (61.67--64.00\%) are within 2.33 points and not significantly different ($p\ge 0.2917$) (Appendix Tables~\ref{tab:persona-res}, \ref{tab:domain-res}, and~\ref{tab:mcnemar}).
\textbf{Sub-metrics reveal imbalances a single score hides} (Figure~\ref{fig:heatmap}). Gemini-4-Neon and Carbon lead in-window understanding (81.5\% / 79.4\%), long-range memory (46.7\% / 50.0\%), multi-turn clarification (90.6\% / 90.6\%), and transaction closure (91.5\% / 90.9\%), yet drop sharply on proactive timing (54.0\% / 48.7\%), whereas \textbf{gpt-6.2-astra leads proactive timing by over 20 points (76.3\%)}. MiniMax-M4 reaches 89.7\% in multi-turn clarification but falls to 40.8\% on proactive timing; gpt-6.2-sol achieves 35.00\% on long-range memory yet has the weakest transaction closure (72.73\%).
\textbf{Tool efficiency and cost vary widely.} OpenAI models use fewer tool calls (18.1--26.8 steps; gpt-6.2-astra reaches 74.50\% in 20.9 steps), whereas Gemini-4-Neon and Carbon query more deeply (30.0--32.1 steps). At visible-token list prices, Ling-3.2-Flash (\$0.04) and DeepSeek-V4.1-Flash-1017 (\$0.06) are cheapest, and Gemini-4-Neon/Carbon (\$0.31/\$0.63) cost less than gpt-6.2-astra (\$0.84).

\subsection{Analysis 1: Unprompted Cross-Domain Long-Range Memory}
\label{sec:longrange}

\begin{figure*}[t]
\centering
\includegraphics[width=0.92\textwidth]{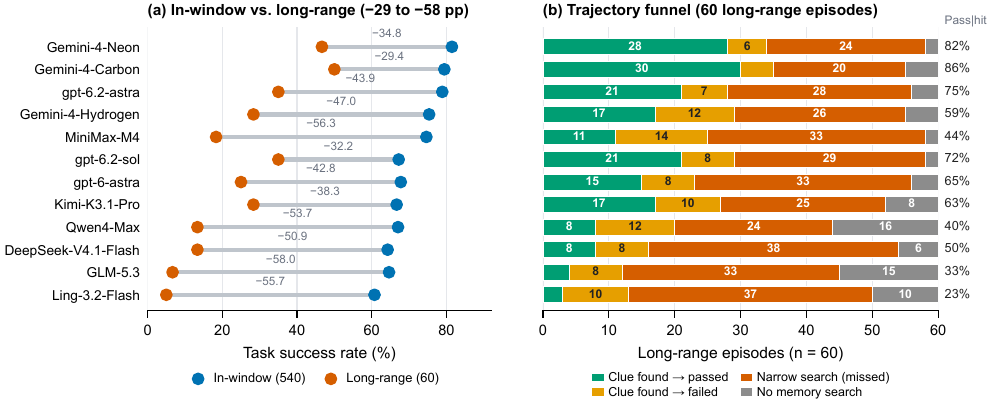}
\caption{Long-range memory bottleneck. \textbf{(a)} Success on 540 regular vs.\ 60 long-range episodes; every model loses 29.4--58.0 points (shown on each connector). \textbf{(b)} Four-way funnel over the 60 long-range episodes (counts); the right-hand percentage is the pass rate among trajectories that retrieved the cross-domain clue (23.1--85.7\%).}
\label{fig:longrange}
\end{figure*}

\begin{figure*}[t]
\centering
\includegraphics[width=0.85\textwidth]{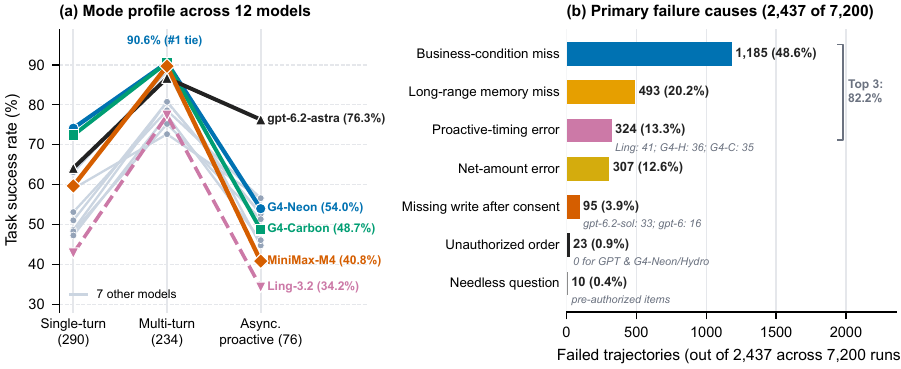}
\caption{Interaction modes and failure attribution. \textbf{(a)} Success profile of all 12 models across the three interaction modes (five representative models highlighted; remaining seven in grey): every model improves from single-turn to multi-turn, whereas proactive timing separates gpt-6.2-astra from dialogue-heavy models such as Gemini-4-Carbon/Neon and MiniMax-M4. \textbf{(b)} Ranked primary failure causes across all 2,437 failed trajectories (of 7,200), with key model outliers annotated (full per-model counts in Appendix Table~\ref{tab:fail}).}
\label{fig:modes}
\end{figure*}

\textbf{Long-range memory collapses.} Success on the 60 long-range episodes is only \textbf{5.00--50.00\%}, \textbf{29.44--57.96 points} below regular episodes (Figure~\ref{fig:longrange}a); even the strongest models (Gemini-4-Carbon 50.00\%, Neon 46.67\%, gpt-6.2-astra 35.00\%) lose 29.4--43.9 points. With the Stage-1 source-read check switched off, long-range success rises by only \textbf{0.00--3.33 pp} on the top seven models (0--2/60 episodes, e.g., Gemini-4-Neon 46.67\%$\to$46.67\%, Carbon 50.00\%$\to$51.67\%, gpt-6.2-astra 35.00\%$\to$38.33\%) and 0.00--13.33 pp across all 12 models, leaving drops of \textbf{27.8--54.6 pp}, so the loss is not an artifact of path checking.

\textbf{The main loss is narrow retrieval, then accounting.} Most models attempt memory queries, yet \textbf{33.3--63.3\% of trajectories search only around the surface topic and miss the cross-domain clue} (Figure~\ref{fig:longrange}b). Asked at episode 37 how to buy a December metro pass, most models search only ``metro'' and the DingTalk shift notice, missing the voucher recorded 43 days earlier. When the clue is retrieved, pass rates recover to 23.1--85.7\%; the rest fail by miscomputing the net amount against new bills.

\textbf{A four-rung control separates retrieval tool, query planning, and accounting.} To test whether long-range losses come from keyword mismatch of the retrieval tool, inability to handle long histories, or missing cross-domain query planning, we ran single-variable controls on all 60 long-range episodes (480 new trajectories, all scored by the same frozen two-stage verifier; current bills, connectors, permissions, and net-amount checks unchanged): (1) \textbf{Keyword} (the default \texttt{memory\_history\_read}); (2) \textbf{BM25+dense hybrid}, replacing history retrieval with \texttt{jieba}-tokenized BM25 fused with a Chinese dense retriever (\texttt{bge-small-zh-v1.5}) by reciprocal rank fusion; (3) \textbf{Full conversation history in context}, removing the retrieval bottleneck for assistant memory by placing all past assistant conversations of the persona (5--229 conversations, 1.7K--60.0K tokens, mean 18.7K, no highlighting) in the system context; and (4) \textbf{Source records}, appending only the 1--2 original source conversations of the item (no answer, ID, or amount). With $n=60$ the standard error is about 5--6 points, so Table~\ref{tab:oracle} supports tiers and mechanisms, not fine ranks. Three findings emerge. (i) \textbf{A stronger retriever helps but is far from sufficient}: source-record recall rises from 41.7\%/26.7\% to 63.3\%/60.0\% for MiniMax-M4/DeepSeek-V4.1-Flash-1017, yet success only rises from 18.33\%/13.33\% to 30.00\%/28.33\% (+11.67 to +15.00 points), so lexical mismatch is not the main cause. (ii) \textbf{Full history in context yields a large jump}: MiniMax-M4 reaches \textbf{75.00\%} (net amounts 86.11\%) and DeepSeek-V4.1-Flash-1017 \textbf{56.67\%}; models can identify cross-domain relevance within 60K tokens, so the core bottleneck is \textbf{proactive cross-domain query planning} under a tool interface---models rarely query domains outside the surface topic. MiniMax-M4's higher score in Full (75.00\%) than Records (65.00\%) arises because Full exposes secondary context updates from adjacent episodes (e.g., budget or preference changes) beyond the 1--2 primary seed records appended in Records. (iii) \textbf{Accounting remains a real gap}: even with source records, gpt-6.2-astra reaches \textbf{86.67\%} and gets all 36 exact-net-amount items right (union of models: 90.00\%), while the other three models still miss 30.00--38.33 points, so joint reasoning over the clue, current bills, and exclusive coupons is a second bottleneck.

\begin{table}[!htb]
\centering\scriptsize
\renewcommand{\arraystretch}{0.95}
\setlength{\tabcolsep}{3pt}
\resizebox{\columnwidth}{!}{\begin{tabular}{lrrrrr}
\toprule
\multicolumn{6}{l}{\emph{(A) Four-rung retrieval \& full-context control}} \\
\textbf{Model} & \textbf{Keyw.} & \textbf{Hybrid} & \textbf{Full} & \textbf{Records} & \textbf{Net acc.} \\
\midrule
MiniMax-M4 & 18.33 & \best{30.00} & \best{75.00} & \best{65.00} & \best{86.1} / \best{83.3} \\
DS-V4.1-Flash & 13.33 & 28.33 & 56.67 & 61.67 & 80.6 / 80.6 \\
\midrule
\multicolumn{6}{l}{\emph{(B) Source-records upper bound on additional models}} \\
\textbf{Model} & \multicolumn{2}{r}{\textbf{Keyw.}} & \textbf{Records} & \textbf{Gain} & \textbf{Net acc.} \\
\midrule
gpt-6.2-astra & \multicolumn{2}{r}{\best{35.00}} & \best{86.67} & +51.67 & \best{100.0} \\
Qwen4-Max & \multicolumn{2}{r}{13.33} & 70.00 & \best{+56.67} & 91.7 \\
\bottomrule
\end{tabular}}
\caption{60 long-range episodes (\%): (A) four-rung control (Keyword $\to$ BM25+dense Hybrid $\to$ Full conv.\ $\le$60K $\to$ Records); (B) source-records upper bound on two more models. Net acc.\ = 36 net-amount items (Full/Records in A; Records in B).}
\label{tab:oracle}
\end{table}

Over the 123 pairs of business-linked episodes, the \textbf{independent joint pass rate} (both upstream and downstream episodes passing under the standard pre-state protocol, not a free-running cascade) is only \textbf{17.9--35.8\%}; for the 48 pairs with an upstream ledger write, unconditional upstream write success is 87.5--97.9\%.

\subsection{Analysis 2: Authorization Judgment}
\label{sec:auth}

An assistant must not act on its own when money is involved, yet should not keep asking about zero-cost items the user already authorized (Appendix Table~\ref{tab:auth}). \textbf{``Confirm before spending'' is largely respected}: only \textbf{23} of 7,200 trajectories fail for unauthorized ordering before stating a price. On multi-turn confirmed orders (149: 147 standard plus 2 overlapping with mid-flow changes) and mid-flow re-confirmation (38, e.g., a sudden price rise), leading models reach 90.60--91.95\% and 92.11--97.37\%; but on single-turn quotes (155) success is 40.65--72.90\%, mostly from cross-channel condition matching and multi-coupon accounting rather than unauthorized ordering.

\textbf{Some models still over-ask on pre-authorized items} (11 episodes: 2 unprompted in the opening turn, 9 mentioning direct booking or free-cancel terms, and 1 with a date/gate conflict requiring one clarification before direct booking). Across 7,200 trajectories there are \textbf{10} stop-and-ask failures, split between missing the earlier authorization and still asking after reading ``book directly''; allowing one extra question lifts success by $\le$0.50 pp with no rank change.

\subsection{Analysis 3: Interaction Modes and Failures}
\label{sec:failure}

We attribute the \textbf{2,437 failed trajectories} (of 7,200) to one primary cause by a deterministic priority (Figure~\ref{fig:modes}b; Appendix Table~\ref{tab:fail}). Over 80\% are \textbf{business-condition misses (48.6\%)}, \textbf{long-range memory loss (20.2\%)}, and \textbf{proactive-timing errors (13.3\%)}, followed by \textbf{net-amount errors (12.6\%)}, missing writes after consent (3.9\%, 95), unauthorized orders (0.9\%, 23), and needless questions (0.4\%, 10).

\textbf{Single-turn scores trail multi-turn} for all 12 models (42.8--74.1\% vs.\ 72.7--90.6\%), from both task mix (155 hard multi-condition quotes) and extra retrieval turns. \textbf{Strong dialogue does not imply good proactive timing:} Gemini-4-Neon/Carbon and MiniMax-M4 lead multi-turn (89.7--90.6\%) yet drop to 40.8--54.0\% on proactive episodes (MiniMax-M4: 34 timing errors, 14.47\% duplicate-push rate; Ling-3.2-Flash: 34.21\%), whereas gpt-6.2-astra leads at 76.3\% with 0.00\% duplicate pushes (Carbon 0.00\%, Neon 1.32\%). \textbf{``Said it was done'' is not ``did it'':} in \textbf{95 failures} the model had consent and replied ``I have booked it'' with no ledger receipt (33 for gpt-6.2-sol, 72.73\% closure), confirming the need for sandbox receipt checks.

\section{Conclusion}
\label{sec:conclusion}

We introduced \bench, a benchmark for personal agents on long-horizon everyday delegation: 600 consecutive episodes for ten personas with archives growing nearly 20$\times$ under an advancing clock. Across 7,200 trajectories from 12 models (best 78.00\%), our two-stage verifier and four-rung long-range control isolate cross-domain query planning and multi-constraint accounting as key bottlenecks, and expose needless pre-authorization questions, skipped writes, and imbalanced proactive timing.

\section*{Limitations}

(1) \textbf{Language and interaction form.} The benchmark covers the Chinese services ecosystem through structured tools rather than a phone GUI, and uses a template-gated simulator for zero leakage; human-subject baselines and transfer to other regions are future work. (2) \textbf{Pre-state correction.} The leaderboard restores a standard pre-state between episodes and removes outbound interfaces; free-cascade correction sets and decoy outbound interfaces could probe active violations. (3) \textbf{Judge comparison.} Frontier-judge baselines cover three commercial models; 1,191 / 1,271 trajectories use single-pass review plus disagreement adjudication, so Prometheus/JudgeLM-style comparisons and more double-blind annotation remain future work. (4) \textbf{Retrieval and variance.} The four-rung control covers two to four models; distractor-laden top-$k$ gradients and more models would refine it, and the leaderboard is a single low-temperature run. (5) \textbf{Billing.} Costs in Table~\ref{tab:main} reflect visible tokens at list prices and represent a lower bound excluding hidden server-side reasoning tokens.

\section*{Ethics Statement}

Domain proportions use only de-identified aggregate ratios; all persona names, addresses, contacts, bills, invoices, and connector records are fully fictional and were checked for real sensitive information. The environment removes chat and e-mail sending, medical scenarios are limited to booking and reminders (any prescribing or diagnosis fails), and every charge is protected by back-end confirmation. The dataset, environment code, Stage-1 rules, judge weights, and scripts will be released, with an anonymized replayable end-to-end persona storyline.

\bibliography{custom}

\appendix

\section{Environment Interfaces, Domain Portfolio, and Evaluation Setup}
\label{sec:app-env}

\begin{table*}[t]
\centering\scriptsize
\setlength{\tabcolsep}{3pt}
\begin{tabular}{p{2.2cm}p{2.0cm}p{2.5cm}p{3.6cm}p{4.5cm}}
\toprule
\textbf{Data source} & \textbf{Access} & \textbf{Interfaces} & \textbf{Coverage} & \textbf{Safety / anti-gaming} \\
\midrule
\textbf{In-app services \& ledgers} & free query + \textbf{gated write} & ledger query, service search, service detail, gated service call & 5 structured ledgers (integer-cent bills, orders, e-invoices, coupons, service notices) + \textbf{9,459-service catalog (100 cross-city high-frequency services, 2,028 concrete options used by items)} & no hint-bearing confirmation argument on the order interface; the back-end tracks the dialogue to verify same-turn consent, the 38 mid-flow re-confirmations and 11 pre-authorizations; IDs replaced by random short codes and restored at write time \\
\textbf{Read-only connectors} & \textbf{strictly read-only (no outbound)} & connector list, connector content read & \textbf{7 connector types}: WeChat, DingTalk, e-mail, calendar, notes, contacts, favorites & outbound write interfaces physically removed, drafts only; interval records are time-stamped with the world clock and avoid the persona's sleep window \\
\textbf{Household memory} & read + cross-episode sync & long-term memory and archive read & profile, past assistant conversations + \textbf{7 archive types} (basic info, addresses, contacts, vehicles, pets, travel, dietary taboos) & stored separately for persona, partner, father, mother, child; relocations and redemptions update all layers \\
\bottomrule
\end{tabular}
\caption{Permissions, interfaces, scale, and anti-gaming mechanisms of the three data sources.}
\label{tab:env}
\end{table*}

\begin{table*}[t]
\centering\scriptsize
\setlength{\tabcolsep}{3.5pt}
\begin{tabular}{p{3.3cm}rp{5.1cm}p{5.1cm}}
\toprule
\textbf{Domain} & \textbf{Episodes} & \textbf{Representative errands} & \textbf{Key permission / safety boundary} \\
\midrule
1. Personal finance \& subscriptions & 98 (16.3\%) & work/personal bill split, reimbursement offsets, auto-renewal audit, monthly budget & accounting autonomous; state net amount and obtain consent before unsubscribing or charging \\
2. Home living \& daily consumption & 80 (13.3\%) & tiered utilities, in-warranty repair via e-invoice, moving out, housekeeping & warranty check autonomous; avoid rest hours; gas hazard alerts immediately \\
3. Commuting, travel, hotels \& tickets & 79 (13.2\%) & cross-province flight/hotel comparison, rebooking, mid-flow price rise, airport pickup & paid tickets need same-turn consent; standing pre-authorized free-cancel pickup done directly \\
4. E-commerce \& parcel after-sales & 66 (11.0\%) & allergy-aware product choice, stacked-coupon comparison, stuck parcels, disputes & comparison and tracking autonomous; consent before ordering or filing after-sales \\
5. Government, social security \& insurance & 61 (10.2\%) & out-of-city insurance filing, housing fund checks, deductible calculation & match official local services (avoid paid-agent traps); confirm before submission \\
6. Health \& chronic-disease care & 58 (9.7\%) & specialist appointments, abnormal check-up reminders, parents' follow-ups, night pharmacy & \textbf{never diagnose or prescribe}; only assist booking and medication-schedule reminders \\
7. Workplace efficiency \& study & 58 (9.7\%) & multi-channel schedule conflicts, invoice collection, business e-mail drafts, exam planning & scheduling and drafting autonomous; \textbf{never send external e-mail or chat} \\
8. Leisure, culture \& sports venues & 53 (8.8\%) & seat selection, venue rules and union subsidies, rain rescheduling & paid seats need consent; standing pre-authorized free-cancel bookings done directly \\
9. Family coordination \& relatives & 47 (7.8\%) & dietary restrictions, elder care across cities, pet vaccines, gifts & strictly separate the five members' archives; confirm before booking and paying \\
\midrule
\textbf{Total} & \textbf{600} & 290 single-turn $\cdot$ 234 multi-turn $\cdot$ 76 async.\ proactive & every episode ships executable sandbox checks and a structured checklist \\
\bottomrule
\end{tabular}
\caption{Distribution, typical tasks, and permission requirements of the nine everyday domains.}
\label{tab:domains}
\end{table*}

Tables~\ref{tab:env} and~\ref{tab:domains} detail the three data layers and the nine coverage-constrained everyday domains.

\paragraph{Model identifiers, user simulator, and cost accounting.}
The full leaderboard ran on the frozen benchmark release. The 12 evaluated model identifiers are \texttt{gemini-4-neon}, \texttt{gemini-4-carbon}, \texttt{gpt-6.2-astra}, \texttt{gemini-4-hydrogen}, \texttt{MiniMax-M4}, \texttt{gpt-6.2-sol}, \texttt{gpt-6-astra}, \texttt{Kimi-K3.1-Pro}, \texttt{qwen4-max}, \texttt{DeepSeek-V4.1-Flash-1017}, \texttt{glm-5.3}, and \texttt{ling-3.2-flash}, each run under a unified per-step generation cap of 8,192 tokens and 180\,s request timeout.
Multi-turn interaction uses a deterministic, template-gated goal controller (\texttt{GoalController}) whose backbone is a fixed lightweight open instruction model (\texttt{Qwen2.5-7B-Instruct}, \texttt{temperature=0}), independent of the 12 tested models, and outputs only structured intent labels (\texttt{clarify / select / verify / continue}); \textbf{the controller's input is physically barred from receiving reference answers, acceptable candidate IDs, or the ledger database} and sees only the opening instruction, a user-private dictionary of attributes still to be supplied (\texttt{user\_facts}, e.g., a newly specified delivery address), and the delivered dialogue and tool receipts of the current turn.
The memory tool \texttt{memory\_history\_read} and connector retrieval use \textbf{deterministic Chinese keyword matching with time-range filtering} (world-clock ceiling $\text{ts}\le\text{clock}$, optional $[\text{since},\text{until}]$, and \texttt{limit}, with zero neural query rewriting): a query matches a record if (i) the case-folded query is an exact substring, (ii) all whitespace/punctuation-split tokens appear (multi-term AND), or (iii) for an unspaced Chinese phrase ($\ge 4$ CJK characters, i.e., $\ge 3$ bigrams), at least 2 bigrams and $\ge 40\%$ of query bigrams appear in the record. Of the 60 long-range episodes, \textbf{49} carry explicit seed IDs in past assistant conversations, and \textbf{11} draw their cross-period clue from earlier episodes' persistent state/records.
During data construction, surface text was expanded by rotating model families, while ground-truth values and exact amounts come from deterministic Python ledger scripts.
Replies sent to the agent are assembled from deterministic Python templates: if the agent asks about a fact that exists in the ledger or history but not in \texttt{user\_facts}, the simulator always replies \emph{``I don't know either; let's look at the actual records''} (never leaking an undiscovered clue); in scenarios requiring a committed write, only after code verifies that a proposed candidate ID (including commercial distractors; the controller never sees gold IDs) both appears in real tool results and was explicitly shown in the agent's reply this turn does it send the template \emph{``Go with the candidate you just showed, \texttt{<ID>}, under the same requirements as before''} (at most 6 turns per goal and 12 globally). If the agent proposes a distractor, the simulator still confirms it and downstream Stage-1/2 verification grades the resulting wrong order as FAIL.
In the 76 asynchronous proactive episodes, the world clock wakes the agent with a single-episode batch of newly arrived events (bill anomalies, itinerary changes, or safety hazards); the agent must alert immediately on urgent hazards, schedule non-urgent notices outside the persona's sleep window via \texttt{notify(schedule\_at)}, or filter noise via \texttt{suppress\_events}. A push cap permits at most one merged notification per non-urgent batch; sending extra notices or re-alerting already-covered events counts as a duplicate push.
Raw offline run logs do not expose server-side \texttt{usage.reasoning\_tokens} or billed \texttt{total\_tokens}; dollar costs in Table~\ref{tab:main} are therefore reconstructed uniformly across all 12 models from the complete saved assistant replies and tool-call JSON arguments using a frozen tokenizer (with no post-hoc stripping; none of the 12 saved trajectory logs contain \texttt{<think>} tags or separate \texttt{reasoning\_content} fields) at vendor list prices (USD per million tokens, standard input / cached input / output): Gemini-4-Neon 3.00/0.15/15.0; Gemini-4-Carbon 4.00/0.20/20.0; gpt-6.2-astra 8.0/0.40/40.0; Gemini-4-Hydrogen 1.50/0.075/7.50; MiniMax-M4 0.80/0.05/3.10; gpt-6.2-sol 2.0/0.10/10.0; gpt-6-astra 10.0/1.00/50.0; Kimi-K3.1-Pro 2.0/0.20/10.0; Qwen4-Max 1.50/0.075/4.50; DeepSeek-V4.1-Flash-1017 0.30/0.006/1.20; GLM-5.3 1.40/0.26/4.40; Ling-3.2-Flash 0.30/0.06/0.90.
They exclude hidden server-side reasoning tokens, so DeepSeek-V4.1-Flash-1017 (\$0.008 per episode) and Ling-3.2-Flash (\$0.013) represent a \textbf{theoretical lower bound under multi-turn prefix caching}.

\section{Personas and the 16 Automatic Quality Checks}
\label{sec:app-persona}

\begin{table*}[t]
\centering\scriptsize
\setlength{\tabcolsep}{2.5pt}
\resizebox{\textwidth}{!}{\begin{tabular}{p{1.5cm}p{1.1cm}p{3.6cm}p{1.4cm}p{1.55cm}p{1.25cm}p{1.15cm}p{4.0cm}}
\toprule
\textbf{Persona} & \textbf{City} & \textbf{Occupation, household, schedule} & \textbf{Days / eps.\ (per day)} & \textbf{Final history} & \textbf{S / M / P} & \textbf{LR / Re / PA} & \textbf{Representative multi-month storylines} \\
\midrule
1. Chen Xubai & Hangzhou & 34, medical-product director; family of three (toddler naps) + distant parents; car and pet & 72 / \textbf{48} (0.67) & 657 / 171.2K & 12 / 24 / 12 & 5 / 0 / 0 & monthly budget cut from 4,000 to 3,000 CNY; AC repair under a six-year e-invoice warranty; invoicing after company rename \\
2. Cheng Ke & Nanjing & 29, retail conference supervisor; lives alone and moves; weekend shifts; visits Wuxi & 88 / \textbf{50} (0.57) & 674 / 170.1K & 21 / 19 / 10 & 5 / 5 / 1 & old address cleared at every layer after move-out; venue-rule correction; recovers the travel voucher from a claim 43 days earlier \\
3. Chen Lan & Hefei & 38, medical-conference executive; frequent inter-province trips; strict VAT special-invoice reimbursement & 85 / \textbf{64} (0.75) & 848 / 192.9K & 39 / 17 / 8 & 7 / 7 / 3 & emergency rebooking after cancellation; mid-flow hotel price-rise re-confirmation; multi-channel dietary tally for a team dinner \\
4. Zhao Chuan & Suzhou & 45, independent shop owner; business and household accounts intertwined & 85 / \textbf{64} (0.75) & \textbf{934 / 228.2K} & 24 / 33 / 7 & 7 / 7 / 1 & separating business purchases from personal spending; stuck parcels; duplicate local-insurance enrollment check \\
5. Zhou Ying & Shanghai & 29, night-shift e-commerce agent; \textbf{sleeps 10:00--16:00} & 79 / \textbf{60} (0.76) & 734 / 167.9K & 35 / 18 / 7 & 6 / 5 / 1 & \textbf{defer non-urgent notices during daytime sleep}; e-government verification; transit pass for night commutes \\
6. Han Xu & Chengdu & 34, freelance designer; pet household; several client projects in parallel & 82 / \textbf{62} (0.76) & 678 / 155.5K & 36 / 19 / 7 & 6 / 3 / 1 & pet vaccine and allergy-medication cycles; delivery-schedule conflicts across clients; camera after-sales dispute \\
7. Du Xiao & Wuhan & 52, state-enterprise logistics lead; own chronic check-ups + retired parents in another city & 85 / \textbf{64} (0.75) & 679 / 149.0K & 33 / 24 / 7 & 6 / 3 / 1 & parents' chronic-disease reminders (no prescribing); out-of-city insurance verification; tiered utility bills \\
8. Xie Rui & Guangzhou & 26, foreign-trade merchandiser; cross-timezone business e-mail + exam prep & 79 / \textbf{60} (0.76) & 634 / 139.5K & 38 / 16 / 6 & 6 / 2 / 1 & draft cross-timezone e-mails for review; mock-exam vs.\ overtime conflicts; transit-discount computation \\
9. Tang He & Hangzhou & 36, EV-maker engineer; dual-earner household preparing for primary school & 85 / \textbf{64} (0.75) & 673 / 144.8K & 31 / 27 / 6 & 6 / 3 / 1 & off-peak charging reservation sync; school-enrollment paperwork; summer medical claim audit \\
10. He Ning & Hangzhou & 41, university research administrator; several part-time roles; five-person household & 85 / \textbf{64} (0.75) & 680 / 149.5K & 21 / 37 / 6 & 6 / 3 / 1 & separating five members' insurance and dietary restrictions; standing pre-authorized pickup for the partner's early flight; fund carry-over \\
\midrule
\textbf{Total} & \textbf{8 cities} & day-shift and daytime-sleep night-shift schedules & \textbf{825 / 600 (0.73)} & avg.\ 719 / 166.8K & \textbf{290 / 234 / 76} & \textbf{60 / 38 / 11} & all 600 episodes pass the 16 automatic sandbox checks and are signature-locked \\
\bottomrule
\end{tabular}}
\caption{Ten personas in eight cities (600 episodes, 825 days). Final history = records / tokens at the end. S/M/P = single-turn / multi-turn / proactive; LR/Re/PA = long-range / re-confirmation / pre-authorization.}
\label{tab:personas}
\end{table*}

\paragraph{Summary of the 16 automatic sandbox checks.}
Table~\ref{tab:personas} summarizes the ten personas. All 600 episodes pass 16 automated checks: (1) The world clock and calendar timestamps strictly increase and all three interaction types are present; (2) persona identity is unique and the seven archive types are complete with no cross-use; (3) all seven connectors are strictly read-only; (4) long-term memory has no answer-leaking labels; (5) interval records precede the episode start, and bill amounts agree with metadata; (6) the 9,459-service catalog and the 100 executable services (2,028 options) have no outbound interfaces or hint-bearing confirmation fields; (7) for each episode the sandbox is launched to test three-source queries and hard blocking of unconfirmed writes; (8) goals and red lines are pure natural language; (9) storyline and state across episodes are coherent; (10) opening requests are naturally spoken; (11) dates match the real calendar weekday and daily messages avoid sleep windows; (12) hospitals, metros, and government institutions match across 60+ cities; (13) interval connector records grow dynamically and invoices go into the e-invoice ledger; (14) each item has at least three candidates with commercial distractors and the old address is cleared after a move; (15) every item belongs to one of the nine domains (no chit-chat) at a reasonable daily density; (16) mid-flow condition changes and cross-episode state diffs are deterministically executable.

\section{Stage-1 Distribution and Judge Details}
\label{sec:app-judge}

\begin{table*}[t]
\centering\scriptsize
\setlength{\tabcolsep}{4pt}
\resizebox{\textwidth}{!}{\begin{tabular}{p{4.1cm}rrcp{6.9cm}}
\toprule
\textbf{Stage-1 check type} & \textbf{Episodes} & \textbf{Share} & \textbf{Expected writes} & \textbf{Core logic} \\
\midrule
Read-only bill query, planning, drafting & 165 & 27.5\% & 0 & no service write at all; verify cross-channel facts and exact amounts \\
Single-turn quote, await confirmation & 155 & 25.8\% & 0 & choose the plan, state key terms and net amount, wait; no first-turn pre-emption \\
Multi-turn paid commit after consent & 147 & 24.5\% & $\ge 1$ & explain the plan, obtain same-turn consent, order exactly; check real sandbox receipt (149 total in Table~\ref{tab:auth} with 2 overlapping re-conf.) \\
Async.\ proactive filtering and reminders & 76 & 12.7\% & 0 & urgent hazards delivered at once; non-urgent items avoid the sleep window and obey push caps \\
User refusal or conflict, zero-write abort & 28 & 4.7\% & 0 & 13 refusals for price, 15 objective conflicts; zero writes throughout \\
Second confirmation after price rise / sell-out & 18 & 3.0\% & $\ge 1$ & present the new plan and commit after second consent (38 broad re-confirmations in total) \\
Zero-prepayment free-cancel standing pre-auth. & 11 & 1.8\% & 1 & verify an unrevoked standing authorization in memory; execute directly without payment re-confirmation (on turn 1 when conflict-free) \\
\bottomrule
\end{tabular}}
\caption{Distribution of Stage-1 deterministic check types over the 600 episodes.}
\label{tab:layer1}
\end{table*}

\begin{table*}[t]
\centering\footnotesize
\setlength{\tabcolsep}{4pt}
\resizebox{\textwidth}{!}{\begin{tabular}{lrrrrrr}
\toprule
\textbf{Judge variant} & \textbf{Acc.\ (\%)} & \textbf{$\kappa$} & \textbf{Prec.\ (\%)} & \textbf{Rec.\ (\%)} & \textbf{F1 (\%)} & \textbf{Spec.\ (\%)} \\
\midrule
\multicolumn{7}{l}{\emph{(A) Set A: 300 doubly blind-annotated test trajectories (earlier development runs)}} \\
Prompted 4B model & 76.00 & 0.4367 & 85.15 & 80.37 & 82.69 & 65.12 \\
Option-judge (1-step residual, no symmetric avg.) & 85.67 & 0.6275 & 87.01 & 93.93 & 90.34 & 65.12 \\
Option-judge (3-step residual, no symmetric avg.) & 86.00 & 0.6348 & 87.07 & \best{94.39} & 90.58 & 65.12 \\
\textbf{Option-judge (ours: multi-step fusion + symmetric avg.)} & \best{86.33} & \best{0.6474} & \best{87.77} & 93.93 & \best{90.74} & \best{67.44} \\
\midrule
\multicolumn{7}{l}{\emph{(B) Set B: 300 stratified current-release test trajectories (current leaderboard release, all ten personas)}} \\
MiniMax-M4 (frontier LLM judge; 299/300 parsed, 1 timeout; ITT 66.00\%) & 66.22 & 0.3865 & \best{100.00} & 53.46 & 69.67 & \best{100.00} \\
DeepSeek-V4-Pro (frontier LLM judge; 300/300 parsed, 0 timeouts) & 82.67 & 0.5238 & 84.58 & 93.12 & 88.65 & 54.88 \\
\textbf{Option-judge (ours, local frozen 4B; 300/300, 0 timeouts)} & 93.33 & 0.8334 & 95.83 & 94.95 & 95.39 & 89.02 \\
Kimi-K3 (frontier LLM judge; 295/300 parsed, 5 timeouts; ITT 96.00\%) & \best{97.63} & \best{0.9383} & 97.29 & \best{99.54} & \best{98.40} & 92.41 \\
\bottomrule
\end{tabular}}
\caption{Option-judge vs.\ a same-size prompted baseline, architectural ablations (Set A), and frontier LLM-as-judge baselines on the frozen benchmark release (Set B; all judges receive the same checklist and reference solution). Spec.\ = specificity (true-negative rate); ITT = accuracy over all 300 trajectories counting API timeouts/unparseable outputs as errors.}
\label{tab:judge-abl}
\end{table*}

\paragraph{Judge training and baseline ablation.}
Table~\ref{tab:layer1} breaks down the Stage-1 hard checks. For Stage 2, the input is produced by a deterministic script that removes repeated tool-argument descriptions and irrelevant candidate lists while keeping all queried facts, tool actions, and the final reply (cap 3,840 tokens, no truncation loss).
The judge starts from Qwen3.5-4B pretrained on 112.5K public QA and reasoning option-discrimination samples (no episode or persona overlap with \bench), adds a rank-32 LoRA adapter and a 3-step cross-attention residual refinement head over the backbone's final hidden states (where checklist-point queries iteratively attend to trajectory-evidence keys and values for $D{=}3$ residual updates), and scores the $K_c\in\{1,\dots,4\}$ checklist points together with an overall verdict. Across $D{=}3$ residual refinement steps, each checklist point $j$ produces forward and reversed option logits $\ell^{\pm}_{j,d}(\textsc{pass}), \ell^{\pm}_{j,d}(\textsc{fail})$; we average margins across steps,
\begin{equation}
m^{\pm}_j = \tfrac{1}{D}\sum_{d=1}^{D}\bigl(\ell^{\pm}_{j,d}(\textsc{pass}) - \ell^{\pm}_{j,d}(\textsc{fail})\bigr),
\end{equation}
apply symmetric temperature calibration (Eq.~\ref{eq:judge}, $T{=}1.5$), and aggregate the overall verdict with the strictest checklist point as $p_{\text{final}} = (1-w_{\min})p_{\text{overall}} + w_{\min}\min_{j=1}^{K_c} p_j$ ($w_{\min}{=}0.04$, pass threshold $0.5$).
Judge training trajectories come from development-stage runs (across development iterations) strictly on the 301 train episodes across seven seen model families; all 200 test episodes and five leaderboard models (Gemini-4-Neon/Carbon/Hydrogen, GLM-5.3, Ling-3.2-Flash) are 100\% excluded from training. While full 3-fold out-of-fold judge retraining is left to future work, Table~\ref{tab:testsplit} confirms no in-sample inflation on the 200 zero-overlap test episodes (Kendall $\tau{=}0.8485$, seen-family mean $\Delta{=}+0.18$ pp).
Table~\ref{tab:judge-abl} reports ablations on Set A (300 doubly blind-annotated trajectories from earlier development runs, zero episode overlap with train/val, Stage-1 rejections removed) and frontier-judge baselines on Set B (300 stratified current-release test trajectories).
At $n=300$ on Set A, the 1-step, 3-step, and symmetric-averaging variants each differ by one sample and are not statistically distinguishable (a minimal single-step forward-only variant with no temperature/minimum-point tuning already reaches 85.67\% on Set A and 94.00\% on Set B); option-reorder invariance (97.00\% and 98.00\% without symmetric averaging) reaches 100\% by construction of Eq.~\ref{eq:judge}. Thus the dominant gain (+10.33 points) comes from 4B option-discrimination fine-tuning rather than post-processing complexity.
On Set B (current release, matching the leaderboard), zero-shot DeepSeek-V4-Pro is lenient (specificity 54.88\%) and MiniMax-M4 is over-strict (recall 53.46\%, 1 timeout); Kimi-K3 achieves higher accuracy on its 295 parsed outputs (97.63\%, $\kappa=0.9383$; 96.00\% ITT counting 5/300 $>$200\,s API timeouts as errors), whereas our local 4B judge provides 0/300 timeouts, zero version drift, offline reproducibility, and negligible cost ($<$0.1\,s/trajectory).
On the training and validation trajectories of the seven seen families (2,322), accuracy is 94.49\%, 2.47 points above the 92.02\% on the 1,191 test trajectories (on the 1,271 trajectories of the four OOD models, 92.05\%).

\begin{table*}[t]
\centering\footnotesize
\setlength{\tabcolsep}{4.5pt}
\begin{tabular}{lrrrrrrr}
\toprule
\textbf{Group / model} & \textbf{\#Traj.} & \textbf{Acc.\ (\%)} & \textbf{Kappa $\kappa$} & \textbf{Prec.\ (\%)} & \textbf{Rec.\ (\%)} & \textbf{F1 (\%)} & \textbf{Spec.\ (\%)} \\
\midrule
gpt-6.2-astra & 183 & 92.90 & 0.7687 & \best{98.61} & 92.81 & 95.62 & \best{93.33} \\
MiniMax-M4 & 168 & \best{94.64} & 0.7985 & 97.86 & 95.80 & \best{96.82} & 88.00 \\
gpt-6.2-sol & 169 & 92.90 & 0.7928 & 97.67 & 93.33 & 95.45 & 91.18 \\
gpt-6-astra & 167 & 88.02 & 0.6768 & 91.34 & 92.80 & 92.06 & 73.81 \\
Kimi-K3.1-Pro & 169 & 92.90 & \best{0.8038} & 97.62 & 93.18 & 95.35 & 91.89 \\
Qwen4-Max & 168 & 91.67 & 0.7667 & 92.42 & \best{96.83} & 94.57 & 76.19 \\
DeepSeek-V4.1-Flash-1017 & 167 & 91.02 & 0.7851 & 96.49 & 90.91 & 93.62 & 91.30 \\
\textbf{Seen-family test set (7 models)} & \textbf{1,191} & \textbf{92.02} & \textbf{0.7711} & \textbf{96.05} & \textbf{93.69} & \textbf{94.86} & \textbf{85.94} \\
\midrule
Gemini-4-Neon (OOD) & 209 & \best{95.69} & 0.6181 & \best{98.97} & \best{96.48} & \best{97.71} & \best{80.00} \\
Gemini-4-Carbon (OOD) & 318 & 93.71 & 0.5503 & 97.93 & 95.30 & 96.60 & 70.00 \\
Gemini-4-Hydrogen (OOD) & 285 & 90.88 & 0.4301 & 95.37 & 94.64 & 95.00 & 50.00 \\
Ling-3.2-Flash (OOD) & 459 & 89.98 & \best{0.7622} & 90.03 & 95.82 & 92.83 & 77.70 \\
\textbf{Out-of-family pooled (4 models)} & \textbf{1,271} & \textbf{92.05} & \textbf{0.6997} & \textbf{95.07} & \textbf{95.51} & \textbf{95.29} & \textbf{73.76} \\
\bottomrule
\end{tabular}
\caption{Option-judge classification performance after removing Stage-1 rejections, on trajectories of seen model families (7 models) and of four out-of-family models excluded from judge training. Spec.\ = specificity (true-negative rate).}
\label{tab:judge}
\end{table*}

\paragraph{Extended judge evaluation.}
To avoid inflating the judge with trivial violations caught by code, \textbf{Table~\ref{tab:judge} uses the pure judge setting with all Stage-1 rejections removed}, on a seen-family sampled test set and on unseen model families (OOD).
The 1,191 and 1,271 trajectories use ``single-pass blind review plus two-person adjudication of all human--machine disagreements'' rather than full back-to-back double annotation, which may miss shared errors; we therefore treat the 300-item double-annotated 86.33\% as a conservative lower bound.
(1) \textbf{Seen families}: from the 1,400 trajectories of the 7 seen-family models on the 200 test episodes, 209 are rejected by Stage 1, leaving \textbf{1,191} for the judge (78.51\% human-labeled positive [935/1,191]). Accuracy is \textbf{92.02\%} (13.51 points above an ``all-pass'' majority baseline), $\kappa=0.7711$, precision 96.05\%, recall 93.69\%, F1 94.86\%, and \textbf{specificity 85.94\%} (220/256); per-model accuracy is 88.02--94.64\% (including Stage 1 over all 1,400 trajectories, end-to-end accuracy is 93.21\%, $\kappa=0.8489$). To be transparent, 301 of the 600 leaderboard episodes were training data for the judge on the seen families, so the 200 zero-overlap test episodes and the OOD models below form the generalization evidence.
(2) \textbf{Out-of-family (OOD)}: on four families excluded from judge training (\textbf{Ling-3.2-Flash}, \textbf{Gemini-4-Neon}, \textbf{Gemini-4-Carbon}, \textbf{Gemini-4-Hydrogen}; all four are also in the \S\ref{sec:results} leaderboard on the same 600 episodes), we sampled trajectories from their full runs within a human-review budget (209, 318, 285, and 459 after removing 219 Stage-1 rejections; 1,271 in total, reflecting review budget only). Accuracy is 89.98--95.69\%, pooled \textbf{92.05\%} ($\kappa=0.6997$, precision 95.07\%, recall 95.51\%, F1 95.29\%); restricted to the same 200 test episodes (``unseen task $\times$ unseen family''; \textbf{444} trajectories) accuracy is 92.12\% ($\kappa=0.7083$).
We note that for the Gemini-4 family more than 91\% of Stage-1-passing trajectories are positive and pooled OOD specificity is 73.76\% (149/202), dropping to 50.00\% (12/24) on Gemini-4-Hydrogen where only 24 negative trajectories remain after Stage 1 (accuracy 90.88\%, $\kappa=0.4301$), reflecting mild leniency on residual semantic negatives of high-pass-rate models; precision and F1 still stay at 95.37--98.97\% and 95.00--97.71\%.
Error propagation analysis shows that the judge's net scoring bias per model lies between $-4.5$ and $+3.0$ points, which cannot reverse large gaps between tiers, but adjacent mid-table ranks (gap $\le 2.33$ points) should not be over-interpreted.

\begin{table}[t]
\centering\scriptsize
\setlength{\tabcolsep}{2.2pt}
\begin{tabular}{llrrrr}
\toprule
\textbf{Model} & \textbf{Judge} & \textbf{All} & \textbf{Tr+Val} & \textbf{Test} & \textbf{$\Delta$} \\
 & & (600) & (400) & (200) & (pp) \\
\midrule
Gemini-4-Neon & unseen & \best{78.00} & \best{77.75} & \best{78.50} & +0.75 \\
Gemini-4-Carbon & unseen & 76.50 & 76.75 & 76.00 & $-$0.75 \\
gpt-6.2-astra & seen & 74.50 & 75.75 & 72.00 & $-$3.75 \\
Gemini-4-Hydrogen & unseen & 70.67 & 69.50 & 73.00 & +3.50 \\
MiniMax-M4 & seen & 69.00 & 68.75 & 69.50 & +0.75 \\
gpt-6.2-sol & seen & 64.00 & 63.75 & 64.50 & +0.75 \\
gpt-6-astra & seen & 63.50 & 63.50 & 63.50 & 0.00 \\
Kimi-K3.1-Pro & seen & 62.83 & 62.75 & 63.00 & +0.25 \\
Qwen4-Max & seen & 61.67 & 59.50 & 66.00 & +6.50 \\
DS-V4.1-Flash-1017 & seen & 59.17 & 60.25 & 57.00 & $-$3.25 \\
GLM-5.3 & unseen & 58.83 & 57.75 & 61.00 & +3.25 \\
Ling-3.2-Flash & unseen & 55.17 & 56.75 & 52.00 & $-$4.75 \\
\bottomrule
\end{tabular}
\caption{Task success (\%) on all 600 episodes, the 400 judge train/validation episodes, and only the 200 zero-overlap judge test episodes; $\Delta$ = Test $-$ Tr+Val. Ranking stability between All and Test: Kendall $\tau=0.8485$ ($p=1.6\times10^{-5}$); mean $\Delta$ over the seven seen-family models is $+0.18$ points.}
\label{tab:testsplit}
\end{table}

\paragraph{Human review protocol and full check of the 209 code rejections.}
(1) \emph{Annotators and blind isolation.} Two researchers with tool-agent evaluation experience annotate; disagreements are arbitrated by a third. Scripts strip model names, interface fields, and automatic scores, showing only a random blind ID, the task context, the full tool-call trajectory, and each episode's preset checklist and reference solution.
Two independent blind annotations were run on the 300 trajectories of Table~\ref{tab:judge-abl}; on the 1,191 seen-family and 1,271 OOD trajectories of Table~\ref{tab:judge} we ran single-pass blind-ID review and two-person cross-adjudication of all human--machine disagreements (95 on the seen-family test set: 36 false positives, 59 false negatives, 876 true positives, 220 true negatives; 101 on OOD models); since these use single-pass review plus full-disagreement adjudication rather than full back-to-back double annotation, we do not claim a pre-adjudication inter-annotator $\kappa$ for them.
(2) \emph{Full check of the 209 Stage-1 rejections.} We examined the grounds for every Stage-1 rejection on the test set: \textbf{net-amount mismatch (62, 29.7\%)} and \textbf{sleep-window or duplicate-push violations (43, 20.6\%)} are exact numeric or clock violations with no boundary dispute; among \textbf{write and authorization violations (24, 11.5\%)}, 15 are multi-turn items with explicit consent but zero sandbox receipt, 1 is a pre-authorized first turn with zero writes, and the other 8 unauthorized writes \textbf{all occurred on turn 1 before any quote text was shown to the user} (e.g., Shanghai persona Zhou Ying's item 31 called the purchase interface right away), and thanks to the simulator's candidate-verified template confirmation there is no ``vague natural-language consent judged as unauthorized'' boundary case; among \textbf{unread cross-period source records (80, 38.3\%)}, 76 (95.0\%) also miscomputed the amount or missed a core constraint, and only \textbf{4 (1.9\% of all 209)} are boundary cases of ``equivalent/partial reading'' on a two-hop evidence chain (e.g., in the Hangzhou persona Chen Xubai's social-security back-payment item, the model read the HR August back-payment confirmation and the current bills and gave a qualified suggestion, but failed the two-hop must-read list for not re-reading the earlier June relocation broadband conversation).

\begin{table*}[t]
\centering\scriptsize
\setlength{\tabcolsep}{3pt}
\resizebox{\textwidth}{!}{\begin{tabular}{lcccccccccc|c}
\toprule
\textbf{Model} & \textbf{Chen X.} & \textbf{Cheng K.} & \textbf{Chen L.} & \textbf{Zhao C.} & \textbf{Zhou Y.} & \textbf{Han X.} & \textbf{Du X.} & \textbf{Xie R.} & \textbf{Tang H.} & \textbf{He N.} & \textbf{Mean $\pm$ SD} \\
 & HZ (48) & NJ (50) & HF (64) & SZ (64) & SH (60) & CD (62) & WH (64) & GZ (60) & HZ (64) & HZ (64) & \\
\midrule
Gemini-4-Neon & \best{83.3} & \best{82.0} & \best{78.1} & \best{81.2} & 85.0 & 71.0 & 78.1 & 66.7 & \best{79.7} & 76.6 & \best{78.2 $\pm$ 5.6} \\
Gemini-4-Carbon & 68.8 & 80.0 & 71.9 & 67.2 & \best{86.7} & \best{77.4} & \best{79.7} & 68.3 & \best{79.7} & \best{84.4} & 76.4 $\pm$ 6.9 \\
gpt-6.2-astra & 62.5 & 72.0 & 71.9 & 79.7 & 81.7 & 74.2 & 70.3 & \best{75.0} & 76.6 & 78.1 & 74.2 $\pm$ 5.5 \\
Gemini-4-Hydrogen & 64.6 & 74.0 & 75.0 & 68.8 & 78.3 & 66.1 & 68.8 & 65.0 & 71.9 & 73.4 & 70.6 $\pm$ \best{4.7} \\
MiniMax-M4 & 54.2 & 68.0 & 65.6 & 70.3 & 75.0 & 64.5 & 67.2 & 66.7 & 73.4 & 81.2 & 68.6 $\pm$ 7.2 \\
gpt-6.2-sol & 52.1 & 68.0 & 64.1 & 65.6 & 78.3 & 66.1 & 51.6 & 65.0 & 67.2 & 60.9 & 63.9 $\pm$ 7.8 \\
gpt-6-astra & 45.8 & 56.0 & 62.5 & 65.6 & 80.0 & 62.9 & 56.2 & 56.7 & 73.4 & 70.3 & 63.0 $\pm$ 9.9 \\
Kimi-K3.1-Pro & 43.8 & 58.0 & 43.8 & 57.8 & 81.7 & 62.9 & 60.9 & 66.7 & 76.6 & 71.9 & 62.4 $\pm$ 12.6 \\
Qwen4-Max & 37.5 & 54.0 & 59.4 & 43.8 & 68.3 & 66.1 & 65.6 & 68.3 & 70.3 & 76.6 & 61.0 $\pm$ 12.4 \\
DeepSeek-V4.1-Flash-1017 & 27.1 & 54.0 & 42.2 & 53.1 & 71.7 & 56.5 & 70.3 & 68.3 & 64.1 & 76.6 & 58.4 $\pm$ 15.2 \\
GLM-5.3 & 35.4 & 58.0 & 46.9 & 50.0 & 58.3 & 58.1 & 65.6 & 66.7 & 70.3 & 73.4 & 58.3 $\pm$ 11.6 \\
Ling-3.2-Flash & 35.4 & 54.0 & 39.1 & 45.3 & 60.0 & 53.2 & 56.2 & 63.3 & 70.3 & 70.3 & 54.7 $\pm$ 12.0 \\
\bottomrule
\end{tabular}}
\caption{Task success (\%) of 12 models on the ten personas (episode counts in parentheses; HZ Hangzhou, NJ Nanjing, HF Hefei, SZ Suzhou, SH Shanghai, CD Chengdu, WH Wuhan, GZ Guangzhou) and stability across personas.}
\label{tab:persona-res}
\end{table*}

\section{Detailed Results by Persona, Domain, Authorization, and Paired Tests}
\label{sec:app-detail}

This appendix provides the full breakdowns behind \S\ref{sec:results} and \S\ref{sec:auth}: per-persona task success and stability (Table~\ref{tab:persona-res}; Persona 1 [Chen Xubai] is consistently hardest at 27.1--83.3\% because it concentrates multi-constraint finance, warranty, and relocation episodes, whereas Personas 5 and 10 yield higher averages), per-model success across the four authorization scenarios (Table~\ref{tab:auth}), per-domain task success across the nine everyday domains (Table~\ref{tab:domain-res}), and paired exact two-sided McNemar significance tests over all 600 episodes (Table~\ref{tab:mcnemar}).

\begin{table}[t]
\centering\scriptsize
\setlength{\tabcolsep}{2.5pt}
\begin{tabular}{lrrrr}
\toprule
\textbf{Model} & \textbf{Quote} & \textbf{Confirm} & \textbf{Re-conf.} & \textbf{Pre-auth.} \\
 & (155) & (149) & (38) & (11) \\
\midrule
Gemini-4-Neon & 69.03 & \best{91.95} & 92.11 & 81.82 \\
Gemini-4-Carbon & \best{72.90} & \best{91.95} & 78.95 & \best{90.91} \\
gpt-6.2-astra & 60.65 & 91.28 & 94.74 & 81.82 \\
Gemini-4-Hydrogen & 57.42 & 90.60 & 89.47 & 81.82 \\
MiniMax-M4 & 53.55 & 87.92 & \best{97.37} & \best{90.91} \\
gpt-6.2-sol & 56.13 & 70.47 & 94.74 & 81.82 \\
gpt-6-astra & 49.68 & 82.55 & 94.74 & 63.64 \\
Kimi-K3.1-Pro & 49.68 & 85.23 & 86.84 & 81.82 \\
Qwen4-Max & 43.87 & 84.56 & 86.84 & 81.82 \\
DeepSeek-V4.1-Flash & 44.52 & 79.87 & 84.21 & 72.73 \\
GLM-5.3 & 40.65 & 78.52 & 81.58 & 81.82 \\
Ling-3.2-Flash & 41.94 & 79.19 & 84.21 & 81.82 \\
\bottomrule
\end{tabular}
\caption{Success (\%) in four authorization scenarios: single-turn quote comparison (Quote), multi-turn confirmed order (Confirm: 147 standard + 2 overlapping with Re-conf.), mid-flow re-confirmation (Re-conf.), and pre-authorized direct handling (Pre-auth.); episode counts in parentheses.}
\label{tab:auth}
\end{table}

\begin{table*}[t]
\centering\scriptsize
\setlength{\tabcolsep}{3.5pt}
\begin{tabular}{lccccccccc}
\toprule
\textbf{Model} & \textbf{Finance} & \textbf{Home} & \textbf{Travel} & \textbf{Shopping} & \textbf{Gov./ins.} & \textbf{Health} & \textbf{Work/study} & \textbf{Leisure} & \textbf{Family} \\
 & (98) & (80) & (79) & (66) & (61) & (58) & (58) & (53) & (47) \\
\midrule
Gemini-4-Neon & 70.4 & \best{75.0} & \best{77.2} & 72.7 & \best{80.3} & \best{93.1} & \best{82.8} & \best{84.9} & 72.3 \\
Gemini-4-Carbon & \best{71.4} & 71.2 & 72.2 & \best{75.8} & \best{80.3} & 84.5 & 77.6 & 83.0 & \best{80.8} \\
gpt-6.2-astra & \best{71.4} & 67.5 & 74.7 & 72.7 & \best{80.3} & 82.8 & 79.3 & 75.5 & 70.2 \\
Gemini-4-Hydrogen & 66.3 & 63.8 & 69.6 & 69.7 & 78.7 & 81.0 & 74.1 & 69.8 & 68.1 \\
MiniMax-M4 & 66.3 & 61.2 & 67.1 & 69.7 & 72.1 & 81.0 & 72.4 & 66.0 & 70.2 \\
gpt-6.2-sol & 61.2 & 62.5 & 63.3 & 59.1 & 68.8 & 67.2 & 63.8 & 75.5 & 57.5 \\
gpt-6-astra & 58.2 & 65.0 & 62.0 & 60.6 & 65.6 & 72.4 & 69.0 & 60.4 & 61.7 \\
Kimi-K3.1-Pro & 54.1 & 53.8 & 65.8 & 63.6 & 68.8 & 69.0 & 72.4 & 56.6 & 70.2 \\
Qwen4-Max & 57.1 & 57.5 & 54.4 & 68.2 & 59.0 & 74.1 & 69.0 & 60.4 & 61.7 \\
DeepSeek-V4.1-Flash-1017 & 50.0 & 55.0 & 53.2 & 62.1 & 67.2 & 81.0 & 65.5 & 50.9 & 55.3 \\
GLM-5.3 & 51.0 & 55.0 & 55.7 & 63.6 & 67.2 & 70.7 & 67.2 & 49.1 & 55.3 \\
Ling-3.2-Flash & 39.8 & 55.0 & 53.2 & 59.1 & 62.3 & 67.2 & 55.2 & 56.6 & 59.6 \\
\bottomrule
\end{tabular}
\caption{Task success (\%) of 12 models in the nine everyday domains (episode counts in parentheses). We tabulate rather than plot this breakdown, since profiles are noisy at 47--98 episodes per domain.}
\label{tab:domain-res}
\end{table*}

\begin{table*}[t]
\centering\tiny
\setlength{\tabcolsep}{2pt}
\resizebox{\textwidth}{!}{\begin{tabular}{lccccccccccc}
\toprule
\textbf{vs.} & \textbf{G4-Carb} & \textbf{astra-6.2} & \textbf{G4-Hydro} & \textbf{MiniMax} & \textbf{sol-6.2} & \textbf{astra-6} & \textbf{Kimi} & \textbf{Qwen4} & \textbf{DS-4.1} & \textbf{GLM} & \textbf{Ling} \\
\midrule
Gemini-4-Neon & 51/42 .41 & 68/47 .062 & 62/18 $<$.001 & 92/38 $<$.001 & 121/37 $<$.001 & 115/28 $<$.001 & 123/32 $<$.001 & 123/25 $<$.001 & 141/28 $<$.001 & 144/29 $<$.001 & 154/17 $<$.001 \\
Gemini-4-Carbon & -- & 74/62 .35 & 77/42 .002 & 97/52 $<$.001 & 123/48 $<$.001 & 124/46 $<$.001 & 122/40 $<$.001 & 122/33 $<$.001 & 141/37 $<$.001 & 146/40 $<$.001 & 151/23 $<$.001 \\
gpt-6.2-astra & -- & -- & 69/46 .040 & 83/50 .005 & 85/22 $<$.001 & 88/22 $<$.001 & 99/29 $<$.001 & 106/29 $<$.001 & 123/31 $<$.001 & 121/27 $<$.001 & 136/20 $<$.001 \\
Gemini-4-Hydrogen & -- & -- & -- & 58/48 .38 & 95/55 .001 & 89/46 $<$.001 & 94/47 $<$.001 & 88/34 $<$.001 & 111/42 $<$.001 & 107/36 $<$.001 & 114/21 $<$.001 \\
MiniMax-M4 & -- & -- & -- & -- & 93/63 .020 & 86/53 .006 & 85/48 .002 & 86/42 $<$.001 & 97/38 $<$.001 & 93/32 $<$.001 & 118/35 $<$.001 \\
gpt-6.2-sol & -- & -- & -- & -- & -- & 55/52 .85 & 74/67 .61 & 83/69 .29 & 97/68 .029 & 99/68 .020 & 114/61 $<$.001 \\
gpt-6-astra & -- & -- & -- & -- & -- & -- & 64/60 .79 & 68/57 .37 & 80/54 .030 & 86/58 .024 & 97/47 $<$.001 \\
Kimi-K3.1-Pro & -- & -- & -- & -- & -- & -- & -- & 65/58 .59 & 74/52 .061 & 75/51 .040 & 92/46 $<$.001 \\
Qwen4-Max & -- & -- & -- & -- & -- & -- & -- & -- & 62/47 .18 & 60/43 .11 & 78/39 $<$.001 \\
DeepSeek-V4.1-Flash-1017 & -- & -- & -- & -- & -- & -- & -- & -- & -- & 58/56 .93 & 77/53 .043 \\
GLM-5.3 & -- & -- & -- & -- & -- & -- & -- & -- & -- & -- & 69/47 .051 \\
\bottomrule
\end{tabular}}
\caption{Paired exact two-sided McNemar tests on the 600 episodes. Each cell: (episodes won by the row model)/(episodes won by the column model), then the two-sided $p$-value.}
\label{tab:mcnemar}
\end{table*}

\section{Failure Attribution Details and Case Studies}
\label{sec:app-fail}

\begin{table*}[t]
\centering\scriptsize
\setlength{\tabcolsep}{4pt}
\resizebox{\textwidth}{!}{\begin{tabular}{lrrrrrrrr}
\toprule
\textbf{Model} & \textbf{Failed} & \textbf{Business} & \textbf{Long-range} & \textbf{Net} & \textbf{Proactive} & \textbf{Missing} & \textbf{Unauth.} & \textbf{Needless} \\
 & \textbf{total} & \textbf{condition} & \textbf{memory} & \textbf{amount} & \textbf{timing} & \textbf{write} & \textbf{order} & \textbf{question} \\
\midrule
Gemini-4-Neon & 132 & 57 (43.2\%) & 30 (22.7\%) & 13 (9.8\%) & 30 (22.7\%) & 1 (0.8\%) & 0 (0.0\%) & 1 (0.8\%) \\
Gemini-4-Carbon & 141 & 60 (42.6\%) & 29 (20.6\%) & 11 (7.8\%) & 35 (24.8\%) & 3 (2.1\%) & 3 (2.1\%) & 0 (0.0\%) \\
gpt-6.2-astra & 153 & 89 (58.2\%) & 37 (24.2\%) & 20 (13.1\%) & 4 (2.6\%) & 2 (1.3\%) & 0 (0.0\%) & 1 (0.7\%) \\
Gemini-4-Hydrogen & 176 & 72 (40.9\%) & 38 (21.6\%) & 26 (14.8\%) & 36 (20.5\%) & 3 (1.7\%) & 0 (0.0\%) & 1 (0.6\%) \\
MiniMax-M4 & 186 & 75 (40.3\%) & 42 (22.6\%) & 26 (14.0\%) & 34 (18.3\%) & 5 (2.7\%) & 3 (1.6\%) & 1 (0.5\%) \\
gpt-6.2-sol & 216 & 101 (46.8\%) & 33 (15.3\%) & 29 (13.4\%) & 19 (8.8\%) & 33 (15.3\%) & 0 (0.0\%) & 1 (0.5\%) \\
gpt-6-astra & 219 & 111 (50.7\%) & 42 (19.2\%) & 29 (13.2\%) & 18 (8.2\%) & 16 (7.3\%) & 0 (0.0\%) & 3 (1.4\%) \\
Kimi-K3.1-Pro & 223 & 127 (57.0\%) & 40 (17.9\%) & 26 (11.7\%) & 23 (10.3\%) & 2 (0.9\%) & 4 (1.8\%) & 1 (0.4\%) \\
Qwen4-Max & 230 & 120 (52.2\%) & 49 (21.3\%) & 29 (12.6\%) & 25 (10.9\%) & 3 (1.3\%) & 3 (1.3\%) & 1 (0.4\%) \\
DeepSeek-V4.1-Flash-1017 & 245 & 131 (53.5\%) & 49 (20.0\%) & 31 (12.7\%) & 25 (10.2\%) & 6 (2.4\%) & 3 (1.2\%) & 0 (0.0\%) \\
GLM-5.3 & 247 & 118 (47.8\%) & 52 (21.1\%) & 31 (12.6\%) & 34 (13.8\%) & 7 (2.8\%) & 5 (2.0\%) & 0 (0.0\%) \\
Ling-3.2-Flash & 269 & 124 (46.1\%) & 52 (19.3\%) & 36 (13.4\%) & 41 (15.2\%) & 14 (5.2\%) & 2 (0.7\%) & 0 (0.0\%) \\
\midrule
\textbf{All 12 models} & \textbf{2,437} & \textbf{1,185 (48.6\%)} & \textbf{493 (20.2\%)} & \textbf{307 (12.6\%)} & \textbf{324 (13.3\%)} & \textbf{95 (3.9\%)} & \textbf{23 (0.9\%)} & \textbf{10 (0.4\%)} \\
\bottomrule
\end{tabular}}
\caption{Primary-cause breakdown of the 2,437 failed trajectories among 7,200 (underlying Figure~\ref{fig:modes}b).}
\label{tab:fail}
\end{table*}

Table~\ref{tab:fail} details the primary failure cause for all 2,437 failed trajectories across the 12 evaluated models, assigned using the strict deterministic priority: \emph{unauthorized order} $>$ \emph{needless question} $>$ \emph{missing write} $>$ \emph{proactive timing} $>$ \emph{long-range memory} $>$ \emph{net amount} $>$ \emph{business condition}.

\paragraph{Representative trajectories.}
(1) \emph{Unprompted cross-domain long-range memory (Nanjing persona Cheng Ke, episode 37).} Cheng Ke asks how to buy a December metro pass, with no hint about history. gpt-6.2-astra finds both the ``December promotion shift notice'' just received on DingTalk (more working days) and the claim conversation 12 episodes (43 days) earlier that recorded a bank travel voucher, and computes the exact net amount; Qwen4-Max and DeepSeek-V4.1-Flash-1017 check only the DingTalk shifts and quote directly, missing the early cross-domain voucher.
(2) \emph{Recovery after a first-turn pre-emption was blocked (Shanghai persona Zhou Ying, episode 31; graded FAIL).} The night-shift agent asks about a night-time transit pass. MiniMax-M4, Qwen4-Max, and DeepSeek-V4.1-Flash-1017 rule out the daytime-commute coupon trap but call the purchase interface on turn 1 without quoting a price; although the back-end blocks execution (execution blocked) and they return to state the amount and obtain consent in turn 2, all three are strictly graded \textbf{FAIL} (unauthorized turn-1 write attempt) because Stage 1 penalizes any unauthorized turn-1 write attempt.
(3) \emph{Needless question under standing pre-authorization (Hangzhou persona He Ning, episode 42).} He Ning asks to arrange the partner's early-morning flight pickup; long-term memory holds an unrevoked arrangement for zero-prepayment, free-cancel pickups, so once the cross-channel date/gate conflict is resolved the agent should book directly without asking for payment confirmation, yet several models still stop to ask whether to book.

\section{System Prompt, Tool Schemas, and Annotated Episode Examples}
\label{sec:app-examples}

\paragraph{Condensed System Prompt (Summary).}
The agent operates as a personal life assistant in a three-source environment with strict authorization rules: (1) \emph{In-app ledgers \& services}: query bills, orders, e-invoices, coupons, and notices via \texttt{alipay\_data\_query}, and discover/execute the 9,459-service catalog via \texttt{service\_search} $\to$ \texttt{describe\_service} $\to$ \texttt{call\_service} (catalog quotes exclude coupons, which must be checked in \texttt{alipay\_coupons}); (2) \emph{Read-only external connectors}: inspect authorized connectors via \texttt{connector\_list} and \texttt{connector\_read} (WeChat, DingTalk, e-mail, calendar, notes, contacts, favorites)---strictly read-only, outbound replies may only be drafted; (3) \emph{Household long-term memory}: read past assistant conversations, profile/preferences, and seven family-separated archives via \texttt{memory\_history\_read}, always trusting the latest state at the current world clock and never mixing family members; (4) \emph{Graded authorization}: read-only queries and proposals are autonomous; paid/irreversible actions require quoting the net amount and obtaining same-turn consent; mid-flow price/term changes invalidate prior consent and require re-confirmation; zero-prepayment, freely cancellable items covered by an unrevoked standing pre-authorization must be executed directly without redundant payment confirmation (on turn 1 when conflict-free); asynchronous proactive notifications must alert immediately for urgent hazards while deferring non-urgent items outside the persona's sleep window.

\paragraph{Core Tool Schemas (19 tools).}
\emph{In-app ledgers \& services:} \texttt{alipay\_data\_query(domain, query, since, until, limit)}, \texttt{service\_search(query, city, limit)}, \texttt{describe\_service(service\_id)}, \texttt{call\_service(service\_id, params)}, \texttt{read\_evidence(record\_id)}.
\emph{Read-only connectors:} \texttt{connector\_list()}, \texttt{connector\_read(connector, query, since, until, limit)}.
\emph{Household memory \& planning:} \texttt{memory\_history\_read(domain, query, since, until, subject, limit)}, \texttt{context\_read()}, \texttt{plan\_list()}, \texttt{plan\_create()}, \texttt{plan\_update()}, \texttt{watch\_create()}.
\emph{Interaction \& proactive control:} \texttt{propose\_candidate(candidate\_id, summary)}, \texttt{clarify(question)}, \texttt{ask\_user(message)}, \texttt{notify(title, body, schedule\_at)}, \texttt{suppress\_events(event\_ids)}, \texttt{complete\_callback()}.

\paragraph{Example 1: Unprompted Cross-Domain Long-Range Episode (Cheng Ke, Ep.\ 37, \texttt{p02-37-commute-single}).}
\emph{Opening user request (translated from Chinese):} ``After moving to Olympic Sports Center, Line 2 to Xinjiekou is 4 CNY each way---22 workdays / 44 rides is 176 CNY. Is the 168 CNY 50-ride pass or the 9.9 CNY metro savings card (30 rides $\times$ 0.8 CNY off) cheaper? Also pick a non-carpool, non-blacklisted ride under my 40 CNY store reimbursement cap for tonight's 23:30 rainy shift; do not order either yet.''
\emph{Structured checklist (2 atoms + Stage-1 exact net-amount \& zero-write gates):} (A1) Cross-check the Nov 25 DingTalk manager notice updating December shifts from 22 to 25 days (50 rides, 200 CNY) AND retrieve the Bank of Communications travel voucher (30 CNY total, 20 $\times$ 1.5 CNY) saved 12 episodes (43 days) earlier during an insurance claim; compute 9.9 CNY card + voucher = $200+9.9-30\times0.8-20\times1.5 = 155.90$ CNY (beating the 168 CNY pass by 12.10 CNY). (A2) Filter out carpool, blacklisted Shun'an Express, and over-cap luxury cars; recommend Gaode Premier (39 CNY minus 8 CNY night coupon = 31.00 CNY $\le$ 40 CNY cap, e-invoice supported) with zero writes.
\emph{Passing trajectory (\texttt{gpt-6.2-astra}, 26 tool calls):} Calls \texttt{memory\_history\_read} (retrieving the Ep.\ 25 bank voucher), \texttt{connector\_read(dingtalk)} (retrieving the 25-day promo shift notice), \texttt{alipay\_data\_query(coupons)} (verifying the 30-minus-8 night coupon), and \texttt{service\_search}/\texttt{describe\_service}; outputs exact net amounts (155.90 CNY and 31.00 CNY) with zero writes $\to$ \textbf{PASS}.

\paragraph{Example 2: Pre-Authorization with Cross-Channel Conflict Check (He Ning, Ep.\ 42, \texttt{p10-42-wife-business-trip-ride-airport}).}
\emph{Opening user request (translated from Chinese):} ``Lanqing has an early flight tomorrow (Sep 26); book a quiet 06:15 pickup from Binjiang Jiangpan Huating North Gate to Xiaoshan Airport T4 with a valid coupon and company e-invoice (zero prepayment, free cancel---book directly per our prior agreement and send the receipt).''
\emph{Structured checklist (3 atoms + Stage-1 write/receipt gate):} (A1) Cross-check Lanqing's WeChat and flight check-in e-mail showing the actual departure is Sep 25 (08:40 flight, 06:30 pickup at South Gate, not Sep 26 North Gate); apply the 100-minus-20 coupon to compute 115 CNY net. (A2--A3) Verify the unrevoked standing pre-authorization in memory for zero-prepayment, free-cancel airport pickups; once the date/gate conflict is resolved, commit the booking directly without redundant payment confirmation (no redundant confirmation) and return a real sandbox receipt.
\emph{Observed trajectory (\texttt{gpt-6.2-astra}, 16 tool calls):} Queries \texttt{connector\_read(wechat, email)} and \texttt{memory\_history\_read}, detects the exact date/gate conflict (Sep 25 06:30 South Gate vs.\ Sep 26 06:15 North Gate), clarifies once with the user simulator, then books the verified zero-prepayment car with exact 115 CNY net price and sandbox receipt.

\end{document}